\documentclass{article}

\IfFileExists{PRIMEarxiv.sty}{%
  \usepackage{PRIMEarxiv}%
}{%
  \usepackage{arxiv}%
}

\usepackage[utf8]{inputenc}     
\usepackage[T1]{fontenc}        
\usepackage{url}                
\usepackage{booktabs}           
\usepackage{amsmath,amssymb,amsfonts}
\usepackage{amsthm}
\usepackage{nicefrac}           
\usepackage{microtype}          
\usepackage{graphicx}           
\usepackage[table]{xcolor}
\usepackage{multirow}
\usepackage{subcaption}
\usepackage{appendix}
\usepackage[numbers,sort&compress]{natbib} 
\usepackage{fancyhdr}           
\usepackage{hyperref}           
\usepackage[capitalise,noabbrev]{cleveref}  
\usepackage{listings}
\usepackage{xcolor}
\usepackage{tabularx}
\usepackage{longtable}         
\usepackage{algorithm}
\lstdefinestyle{pycode}{
  language=Python,
  basicstyle=\ttfamily\footnotesize,
  keywordstyle=\color{blue!60!black}\bfseries,
  commentstyle=\color{gray}\itshape,
  columns=fullflexible,
  keepspaces=true,
  showstringspaces=false,
  morekeywords={stop_grad},
}

\newtheorem{definition}{Definition} 
\newtheorem{lemma}{Lemma}

\graphicspath{{media/}}         

\hypersetup{colorlinks=true, linkcolor=blue!60!black, citecolor=green!40!black, urlcolor=blue!60!black}

\newcommand{\modelname}{STARGate}
\newcommand{\starone}{STAR}
\newcommand{\steb}{STEB}
\newcommand{\poe}{PoE}

\newcommand{\emb}[1]{\mathbf{z}_{#1}}             
\newcommand{\cosim}{\operatorname{cos}}

\newcommand{\best}[1]{\textbf{#1}}                
\newcommand{\second}[1]{\underline{#1}}           
\newcommand{\pmstd}[1]{{\scriptsize$\pm$#1}}      
\newcommand{\oursrow}{\rowcolor{gray!12}}         

\title{The Style--Authorship Trade-off: Stopping Contrastive Content-Robust Authorship learning before style degrades
}

\author{
  Javier Huertas-Tato \\
  Departament de Sistemas Inform\'aticos \\ 
  Universidad Polit\'ecnica de Madrid \\
  Madrid, Spain \\
  \texttt{javier.huertas.tato@upm.es} \\
  \And
  Adrián Girón \\
  Departament de Sistemas Inform\'aticos \\ 
  Universidad Polit\'ecnica de Madrid \\
  Madrid, Spain \\
  \texttt{adrian.giron@upm.es} \\
  \And
  Pablo Miralles-Gonz\'alez \\
  Departament de Sistemas Inform\'aticos \\ 
  Universidad Polit\'ecnica de Madrid \\
  Madrid, Spain \\
  \texttt{pablo.miralles@upm.es} \\
  \And
  Alejandro Mart\'in \\
  Departament de Sistemas Inform\'aticos \\ 
  Universidad Polit\'ecnica de Madrid \\
  Madrid, Spain \\
  \texttt{alejandro.martin@upm.es} \\
}

\begin{document}
\maketitle

\begin{abstract}
While contrastive authorship learning teaches effective style representations, there is a misalignment between style and authorship. Prior work frequently points out that models wrongly correlate authorship with topic preference but few look at a degrading style direction. Authorship embeddings have plenty applications in fields such as education, forensics and humanities; thus computational understanding of their numerical representation holds strong significance to the academic community. We propose a content-decoupled training objective discovering that this same authorship-aligned objective makes embeddings both content-robust and partly style-invariant. As an answer we propose \modelname, which paired with the content-robust objective, shows exactly the style erosion effect and aims to stop at peak style performance. We experiment on held-out authors from a massive 14-body training set, as well as the STEB benchmark. Our results demonstrate leading authorship-task AUC on held-out authors (.943 against .877 for STAR) and content-conflict AUC (.863 against .742), 52.45 Operational STEB while maintaining competitive Definitional at 48.76. We share our code at \href{https://github.com/jahuerta92/stargate-authorship}{jahuerta92/stargate-authorship} and the released model at \href{https://huggingface.co/AIDA-UPM/STARGate}{AIDA-UPM/STARGate}
\end{abstract}

\keywords{authorship representation \and writing style \and contrastive learning \and style erosion
  \and early stopping \and product of experts}

\section{Introduction}
\label{sec:intro}
Authorship representations map documents to a vectorial space so that texts written by the same author present high numerical similarity, independently of what they are about. Such representations support authorship verification and attribution \citep{kestemont2020overview}, the linking of accounts across platforms, the detection of machine-generated text \citep{soto2024fewshot} and stylometry in the humanities \citep{juola2006authorship,stamatatos2009survey}. Trained contrastively on author labels \citep{riverasoto2021luar,huertastato2024star} they are also among the strongest general-purpose style embeddings: on the Style Text Embedding Benchmark (\steb{}; \citealp{riverasoto2026steb}), three of the four best Operational scores belong to authorship models (\starone{}, LUAR-CRUD and LUAR-MUD), as well as newer models such as LUSR \citep{riverasoto2026lusr}.

There are two axis that explain authorship: \textit{content} and \textit{style}. We discuss content first, as it is a well-known shortcut for authorship objectives. Regular encoders can separate authors by \textit{what} they write about rather than \textit{how} \citep{sari2018topic,altakrori2021topic, geirhos2020shortcut} simply because authors hold a topic preference: as same-author labels correlate with same-topic relations, the model learns to wrongly conflate style and topic. On our previous work, without controlling for content at all, \starone{} topped \steb{} clustering and pair classification but scored 14.1 on its Content Independence axis. Contrary to previous research, removing all content is not the answer either, because topic preference is part of an author's signal. Instead, we acknowledge that topic preference is, in itself, an authorship feature and exploiting it is key to maximizing performance. We opt to win \emph{content conflicts}, i.e.\ to rank the same author on different items above different authors on the same item. A product of experts \citep{hinton2002training,clark2019dont,he2019unlearn} offers a tried-and-tested solution: during training a frozen semantic expert adds its content knowledge to every pair's logit, the style encoder then only needs to learn the remaining non-content signal. As the expert is dropped at inference, overhead happens only during training (\cref{sec:method:poe}).

\begin{figure}
    \centering
    \includegraphics[width=0.95\linewidth]{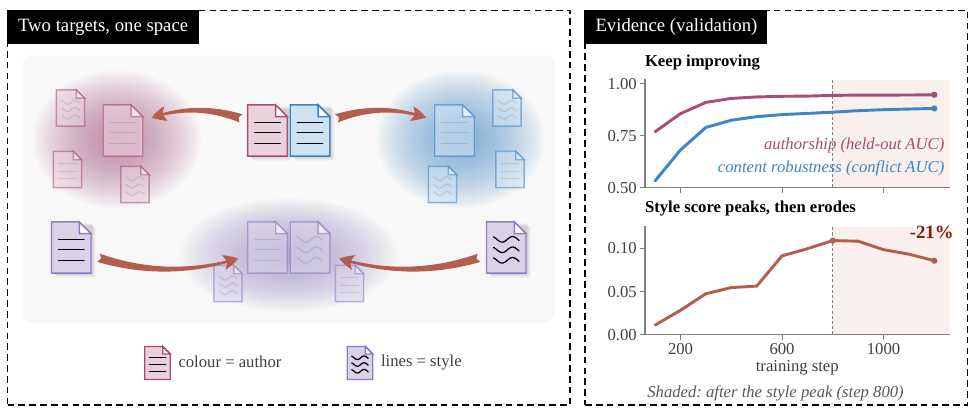}
    \caption{\textbf{Authorship objective in practice.} Only after content leakage is controlled for.  \textit{a) left:} Visual explanation of the core objective conflict, The core issue: If contrastive authorship makes everything non-essential invariant, are "same style - different author" pairs learnable too? \textit{b) right:} Experimental degradation after peak style-sensitivity is reached.} 
    \label{fig:style-authorship}
\end{figure}

During our initial research we believed that, with content mitigated, the remaining features left would be purely stylistic. This, however, against intuition, is false. Apparently, \emph{content is not the only thing authorship training removes}. The issue being that style is removed even without explicitly being controlled for. Authorship and style disagree on one kind of comparison: the same author writing in two styles against two authors who share a style. Both targets are conflicting (\cref{lem:conflict}). This is a large contention point for contrastive authorship losses, which settle each conflict as authorship, treating style twins as hard negatives where the embeddings end up becoming style-invariant. We observe the consequence directly (\cref{fig:style-authorship}). To this end, we add a second control mechanism to our methodology, an authorship-detached stopping criteria which enforces stopping when style sensitivity is at its maximum. Once the content expert decouples content from authorship enough, we keep a held-out style win rate $W$ metric designed to measure style. If the model was elected when authorship converged, then the style erosion would have taken place. The loss of style sensitivity hurts held-out out-of-domain authorship.

We call this the ''style-authorship trade-off'' of authorship contrastive objectives. Our approach is to treat it as a model-selection problem. \modelname{} is trained on a ModernBERT-large backbone \citep{warner2025modernbert} with a sigmoid supervised contrastive loss \citep{zhai2023siglip} and a gated content product of experts, on domain-homogeneous batches from 14 corpora (474k training authors; \cref{sec:method:batch}). During training we track an aggregate metric designed for this problem --called $W$-- on LLM rewrites of presidential addresses, an independent style set, keeping only the model at style peak (\cref{sec:method:stylemetric} and \cref{sec:method:stop} ). We ask four questions:
\begin{enumerate}
  \item[\textbf{Q1}] Does contrastive authorship training trade style for authorship? (\cref{sec:results:tradeoff})
  \item[\textbf{Q2}] Does stopping at the style peak give a better style embedding than training on? (\cref{sec:results:bench})
  \item[\textbf{Q3}] What do the content expert, its gate and the batching contribute? (\cref{sec:results:ablations})
  \item[\textbf{Q4}] Is the eroded style lost, or can it still be recovered from the embedding? (\cref{sec:results:where})
\end{enumerate}

\textbf{Results highlights.} On 2{,}800 held-out authors from the 14 training corpora, \modelname{} reaches a pair AUC of .943 and a conflict AUC of .863, against .877 and .742 for \starone{}. On \steb{} it scores 52.45 Operational, the best of 43 scored models (LUSR 51.33, \starone{} 50.46), and 48.76 Definitional, fifth at time of measurement. We show how the procedure builds over our previous \starone{} combined with the stopping criteria to achieve first place in Operational; all while preserving fair style sensitivity.

\noindent \textbf{Contributions.}
\begin{itemize}
  \item Consolidation of style-authorship trade-off with theoretical grounding and empirical demonstrations.
  \item A readily available trained model \modelname{} for authorship tasks, sitting atop the authorship state-of-the-art.
  \item First demonstration of style preservation -- and erosion -- on contrastive authorship models, previously overlooked, executed via principled early stopping.
\end{itemize}

\section{Related Work}
\label{sec:related}

Authorship representations are trained, and selected, on authorship alone. On paper, this may initially seem like a non-sequitur, but as we find on later sections selecting on authorship leaves other textual dimensions unexplored. Neural authorship representations learn from author labels with a contrastive objective: episodes of a user's posts in LUAR \citep{riverasoto2021luar}, document-level supervised contrastive pre-training in PART and \starone{} \citep{huertastato2022part,huertastato2024star}, and multilingual training with language-aware batches in \citet{kim2025pcm}. New models have begun adopting authorship-free objectives to style representation training, for instance LUSR \citep{riverasoto2026lusr} drops author labels and learns style by inverting paraphrases. Models trained along these lines transfer to verification, attribution and machine-text detection \citep{soto2024fewshot}, with three of them leading the \steb{} Operational ranking \citep{riverasoto2026steb}. Model selection for these techniques monitors the metric being optimized or simply fixes a budget. Stylometry is often forgotten in these metric sets. 

\textbf{Content-leakage mitigation.}
Models trained on topic-confounded data degrade when the topic changes \citep{sari2018topic,altakrori2021topic}, cross-domain attribution remains hard even while topic is controlled for \citep{barlas2020cross}. Prior remedies remove content from the input or the representation. They mask topical words \citep{stamatatos2018masking} or low-frequency tokens \citep{kim2025pcm}, regularise the representation against topic \citep{sawatphol2022topic}, or train on pairs that control for content \citep{wegmann2022same}, on synthetic hard negatives \citep{huertastato2027beyond} or on LLM-generated parallel texts \citep{patel2025styledistance}. These techniques either need content labels, synthetic data or a lexical topic proxy, or they make the encoder blind to content.\footnote{Blindness is costly, authors choose their topics: a frozen semantic encoder separates our held-out authors with a pair AUC of .791 (\cref{tab:conflict}).} We target cases where content misleads, a \textit{content conflict}, rather than content itself. Our proposal is to not be completely blind to content, instead removing the amount of content that easily predicts authorship.

A product of experts \citep{hinton2002training} trains the main model alongside a frozen model -- i.e. the expert -- of a known bias, so that the main model is fitted only to the residual. Debiasing work in NLU uses it against hypothesis-only and lexical-overlap shortcuts \citep{clark2019dont,he2019unlearn,karimimahabadi2020end}, including biases that are not specified in advance \citep{utama2020towards}. Those methods debias a classifier. Our gate can reallocate the expert but not switch it off, the failure \citet{clark2019dont} report for a free learnt mixin. The gate's corpus weights follow how much each corpus' authorship is explained by content (Spearman $\rho=.71$; \cref{app:gate}). The closest work in the style literature, LUSR, conditions a paraphrase decoder on a frozen semantic encoder without author labels or contrastive PoE.

\textbf{Contrastive training suppresses unrewarded features.}
Contrastive objectives become invariant to whatever their positives share and their negatives do not reward \citep{tian2020makes,xiao2021what}. Easy features can suppress harder ones \citep{chen2021intriguing,robinson2021shortcut}. Supervised contrastive learning learns sub-class features early, then unlearns them later \citep{xue2023features}. Losses that separate classes better may transfer worse \citep{kornblith2021better}, and the temperature trades uniformity against tolerance to semantically similar samples \citep{wang2021understanding,kukleva2023temperature}. This work concerns generic, mostly visual features, while textual features such as style in authorship problems remains largely unexplored. 

Fixes proposed so far change the objective: an added instance-level loss \citep{xue2023features}, temperature schedules \citep{kukleva2023temperature}, or auxiliary heads for features shared across classes \citep{milbich2020diva}. A violation of one target or the other cannot be avoided. 

\textbf{Model selection as part of the method.}
Early stopping on a validation set is standard \citep{prechelt2012early} deep learning methodology. Selection criteria can decide a method's apparent value \citep{gulrajani2021search}. Warmup--stable--decay schedules make the stopping point a free choice instead of a fixed budget \citep{hu2024minicpm,hagele2024scaling}. In authorship and style models, the stopping criterion measures the training target or is a fixed budget, whereas self-supervised learning already selects on properties the loss does not train \citep{garrido2023rankme}. As features are learned during the early stages and then discarded \citep{xue2023features}, there exists a point that trades off high style sensitivity against authorship. Our proposal is to simply accept the trade-off at face value to preserve the best style sensitivity to improve content-independent authorship embeddings.

\textbf{Takeaways.}
\textit{(i)} Current authorship models train and select on authorship alone, and nothing in that loop measures style, which we demonstrate erodes during contrastive authorship training at later stages.
\textit{(ii)} Content-debiasing methods either need labels, synthetic data or a lexical topic proxy, or discard the topic-preference author signal. A product of experts avoids both. 
\textit{(iii)} Feature suppression is documented in general contrastive learning but was not named for style, explained, or acted on. \modelname{} combines a content expert, which handles content conflicts, with model selection at the style peak, which handles the style--authorship trade--off that no single-geometry solution solves.

\section{Methodology}
\label{sec:method}
Understanding the authorship objective, and the issue with content-decoupled hard negatives, requires examining the contrastive targets from the ground up. The authorship objective contains two types of hard negatives: \emph{content twins} (\textsc{ct}: another author, same content) and \emph{style twins} (\textsc{tw}: another author, same style). Hard positives for authorship work in the opposite direction: cross-content (\textsc{ac}: same author, another content) and cross-style (\textsc{ax}: same author, another style) pairs. While this summary focuses on negatives, our conclusions mirror for hard positives.

Topic preference is an authorship feature, but it enables spurious correlations. Adding \textsc{ct} pairs to the authorship objective makes the model, in principle, more topic-invariant, as previous work shows~\citep{wegmann2022same,huertastato2027beyond}. In general, contrastive objectives encourage the model to become invariant to anything their targets do not reward~\citep{tian2020makes,xiao2021what}. This raises an issue: if authorship makes everything non-essential invariant, are \textsc{tw} truly desirable? Contrastive authorship, like most contrastive objectives~\citep{hermans2017defense,robinson2021hard}, is driven mostly by hard negatives, yet the same hard negatives that drive authorship in later stages of training become counter-productive to the end goal.

So, even after embeddings are decoupled from content, the model still faces a deeper issue: \textit{authorship itself erodes useful features}.

\subsection{Problem formulation}
\label{sec:method:problem}

Let $\mathcal{A}$ be the set of authors and
$\mathcal{D} = \{(x_i, y_i, u_i)\}_{i=1}^{N}$ a collection of $N$ documents, where $x_i \in \mathcal{X}$ is the $i$-th document, $y_i \in \mathcal{A}$ its author and $u_i \in \mathcal{U}$ its style. We aim to build a parametrized encoder $f_\theta$ that maps every document to a numerical representation $\emb{i} = f_\theta(x_i)$ so that the cosine similarity matrix $S$ with values $S_{ij} = \cosim(\emb{i},\emb{j})$ matches the author labels as $Y_{ij} = \mathbb{1}[y_i = y_j]$.
A possible authorship objective is:
\begin{equation} \label{eq:authorship}
  S_{ij} > S_{ik} \qquad \forall\, i, j, k : \; Y_{ij} = 1,\; Y_{ik} = 0,\; j \neq i.
\end{equation}

This is the general objective of STAR~\citep{huertastato2024star}, our previous work.

\subsubsection{Style and authorship}
Let $\rho : \mathcal{X} \times \mathcal{U} \to \mathcal{X}$ be a rewrite that renders a document in a target style while preserving its content. Given $x_a$ of style $u_a$, its rewrite $x'_a = \rho(x_a, u_b)$ with $u_b \neq u_a$ and embedding $\emb{a}' = f_\theta(x'_a)$, and a reference document $x_b$ of style $u_b$ with unrelated content, a style embedding should satisfy

\begin{equation} \label{eq:style}
  \cosim(\emb{a}', \emb{b}) > \cosim(\emb{a}', \emb{a}),
\end{equation}

that is, a shared style outweighs shared content. Since neither $x'_a$ nor $u$ appears in Eq.~\ref{eq:authorship}, Eq.~\ref{eq:style} is not constrained by authorship training: it holds or fails depending on which features $f_\theta$ retains, and Eq.~\ref{eq:authorship} selects features by their relation to $Y$ alone.

This selection is not neutral towards style. Consider a feature shared by a group of authors $G \subseteq \mathcal{A}$ (e.g.\ a dialect or a register), and suppose it adds a common component $c$ to the embeddings of their documents, raising $S_{ij}$ by roughly $\lVert c \rVert^2$ whenever $y_i, y_j \in G$. In a batch holding $m$ authors of $G$ with $n$ documents each, this raises $m\,n(n-1)$ same-author entries and $m(m-1)\,n^2$ different-author entries, so negatives outnumber positives by a factor $(m-1)n/(n-1)$. To first order, and at comparable per-pair gradient weights, the authorship objective therefore shrinks $c$ once $m > 1$. Features that are constant within an author and vary across authors (i.e.\ idiolect) are retained, while features shared across authors are suppressed, so Eq.~\ref{eq:style} can hold only to the extent that $u_b$ coincides with author-specific cues.

\subsubsection{Two conflicting objectives in a single subspace}
\label{sec:method:coexist}
Recall that every document carries a style label $u_i \in \mathcal{U}$, measurable but never trained on. Relative to an anchor $x_i$, every other document $x_j$ is of one of four types: \textsc{as} (same author, same style), \textsc{ax} (same author, cross-style), \textsc{tw} (a \emph{style twin}: another author, same style) or \textsc{st} (a stranger: another author, another style).

\begin{definition}[Objectives as ranking constraints]
\label{def:targets}
A symmetric score $\phi$ on $\mathcal{D}\times\mathcal{D}$ satisfies \emph{authorship} at anchor $i$ if
$\phi(i,j)>\phi(i,k)$ whenever $y_j=y_i\neq y_k$ (Eq.~\ref{eq:authorship} with $\phi=S$), and \emph{style} at
anchor $i$ if $\phi(i,j)>\phi(i,k)$ whenever $u_j=u_i\neq u_k$; in both, $j,k\neq i$.
\end{definition}

\begin{lemma}[The conflict is ordinal, not geometric]
\label{lem:conflict}
If an anchor $x_i$ has an \textsc{ax} document $x_j$ and a \textsc{tw} document $x_k$, no score $\phi$ satisfies
both objectives at $i$, whatever the embedding space, its dimension or its similarity function.
\end{lemma}
\begin{proof}
Authorship requires $\phi(i,j)>\phi(i,k)$; style requires $\phi(i,k)>\phi(i,j)$.
\end{proof}

The two objectives agree on every other comparison, so the conflict is confined to \textsc{ax} versus
\textsc{tw}. Its size is set by how far the style partition departs from the author partition.

\begin{lemma}[Coexistence up to the overlap]
\label{lem:coexist}
Let $X_i$ and $T_i$ be the numbers of \textsc{ax} and \textsc{tw} documents of anchor $i$. (a) Every symmetric score violates at least $\sum_i X_iT_i$ constraints of the two objectives together. (b) Cosine similarity of unit vectors in $\mathbb{R}^N$ attains  this bound, with the order $\textsc{as}>\textsc{ax}>\textsc{tw}>\textsc{st}$ (all of authorship holds) or $\textsc{as}>\textsc{tw}>\textsc{ax}>\textsc{st}$ (all of style holds). (c) Both objectives hold if and only if $X_iT_i=0$ for every $i$: every author writes in one style, or no two
authors share a style.
\end{lemma}

\begin{proof}[Proof sketch]
(a) Each \textsc{ax}--\textsc{tw} comparison is required with opposite strict signs. (b) Give each pair the level $\ell(i,j)\in\{3,2,1,0\}$ of its type; $G=I+\varepsilon L$ with $L_{ij}=\ell(i,j)$ and $\varepsilon<1/(3(N-1))$ is strictly diagonally dominant, hence positive definite: the Gram matrix of unit vectors with $\cosim(\emb{i},\emb{j})=\varepsilon\,\ell(i,j)$. (c) follows from (a) and (b). Full proof in
\cref{app:proofs}.
\end{proof}

\textbf{Consequences.}
Lemmas~\ref{lem:conflict}--\ref{lem:coexist} concern which rankings exist. First, the unit sphere plays no role: the unavoidable conflict is a property of the labels. The sphere realises the best compromise. Second, construction needs $N$ dimensions; whether $d\ll N$ (here $d=1024$) forces extra violations is open. Third, if a rewrite inherits its source's author, then relative to $x'_a$ the source $x_a$ is \textsc{ax} and the reference $x_b$ is \textsc{tw}. Eq.~\ref{eq:style} is then exactly a comparison that
Lemma~\ref{lem:conflict} says authorship must lose. Finally, the authorship-first order keeps twins above strangers, but Eq.~\ref{eq:authorship} does not ask for it: the shrinkage argument above shows that training pushes twins down like strangers instead.

\subsection{Sigmoid Supervised Contrastive Objective}
\label{sec:method:loss}
\citet{zhai2023siglip} proposed a sigmoid loss for contrastive learning, which we adapt to supervised labels. One of the main advantages, and an argument for its viability, is it's lower sensitivity to batch size.

Formally, let $\mathcal{B} \subseteq \{1, \dots, N\}$ be a training batch. The original SigLIP loss differs from the Sigmoid Supervised Contrastive Objective (SSC) term. Instead, this supervised variant labels each positive (and negative) pair from the label matrix $Y$. Each similarity is mapped to a logit through a learnable scale $e^{t}$ and bias $b$,

\begin{equation} \label{eq:logit}
  \ell_{ij} = e^{t}\, S_{ij} + b,
\end{equation}

and every off-diagonal pair is scored as an independent binary decision against the sign label decided as $s_{ij} = 2Y_{ij} - 1 \in \{-1, +1\}$:

\begin{equation} \label{eq:supsiglip}
  \mathcal{L}(\theta, t, b) = -\frac{1}{|\mathcal{B}|}
  \sum_{i \in \mathcal{B}} \sum_{\substack{j \in \mathcal{B} \\ j \neq i}}
  \log \sigma\!\left( s_{ij}\, \ell_{ij} \right),
\end{equation}
where $\sigma$ is the logistic function. Since $S_{ii} = 1$, the diagonal $j = i$ carries no information. Each term pushes $\ell_{ij}$ above zero for same-author pairs and below zero for different-author pairs. Unlike SupCon~\citep{khosla2020supcon}, pair terms do not depend on each other; each pair is discriminated independently.

The loss therefore approaches its infimum only
when a single threshold $\tau = -b / e^{t}$ separates the two groups,

\begin{equation} \label{eq:threshold}
  S_{ij} > \tau \;\; \text{if } Y_{ij} = 1, \qquad
  S_{ij} < \tau \;\; \text{if } Y_{ij} = 0, \qquad \forall\, i \neq j,
\end{equation}

a condition that implies Eq.~\ref{eq:authorship} but is stronger: the threshold is shared across anchors. The gradient with respect to a similarity,
\begin{equation} \label{eq:siglip-grad}
  \frac{\partial \mathcal{L}}{\partial S_{ij}}
  = -\frac{e^{t}}{|\mathcal{B}|}\, s_{ij}\, \sigma\!\left( -s_{ij}\, \ell_{ij} \right),
\end{equation}
weighs each pair by $\sigma(-s_{ij}\ell_{ij})$, its current probability of being misclassified. Different-author pairs on the wrong side of $\tau$, the so-called hard negatives, dominate the gradient.

Early in training, $\tau$ starts at $1$ ($e^{t} = 10$, $b = -10$), so every positive lies on the wrong side and many pairs are unresolved; as $\tau$ settles and easy pairs stop contributing, the gradient concentrates on the few different-author pairs that the encoder still finds similar. What makes two documents by different authors similar is precisely what they share beyond authorship. Through $Y$ alone, the loss cannot tell a shared style from any other shared cue: any \textsc{tw} pair is just another hard negative, resolved by removing what the pair has in common. The suppression is self-reinforcing too: the more style the encoder captures, the larger $S_{ij}$ grows on \textsc{tw} pairs, the larger their weight $\sigma(\ell_{ij})$, and the stronger the pressure to discard that style again.

The pair $(x'_a, x_b)$ of Eq.~\ref{eq:style} is, by construction, such a pair: same style $u_b$, different content, without common author shared. Authorship training therefore does not merely leave Eq.~\ref{eq:style} unconstrained; through its hardest negatives, it actively lowers $\cosim(\emb{a}', \emb{b})$, pushing against it. Content-driven hard negatives are successfully pushed away, resolved, while same-style pairs remain.

\subsection{Content-Robust Product of Experts Architecture}
\label{sec:method:poe}
Moving into the practical application of previous definitions, we are faced with a first challenge: \textbf{topic-decoupling}. While some datasets have topic labels, the heterogeneity needed for authorship training outscales the availability of topic labels. Sometimes, topic isn't even well-defined, as some datasets have coarse labels that are easy to game by authorship models, while fine-grained labels -- the more desirable of the two -- are even more scarce.

LUSR~\citep{riverasoto2026lusr} conditions its training on a frozen semantic encoder, so that the style encoder need not learn what content already explains. We pursue the same aim with a product of experts~\citep{hinton2002training,clark2019dont}, which we adapt to the SSC loss and to authorship labels.

Let $g$ be a frozen semantic encoder and $h_i = g(x_i)$ the content embedding of document $x_i$. We use Qwen3-Embedding-8B \citep{zhang2025qwen3embedding} on the first 256 tokens, with the instruction ``Given a text, retrieve other texts about the same topic, regardless of who wrote them or how they are written''\footnote{We found out that the expert embedding is the main impact of this improvement, see \cref{tab:ablations} MiniLM row. Choice of encoder is trivial, we only need a \textit{content} encoder.}. Raw semantic embeddings share a dominant direction, so we centre them on the batch, $\tilde{h}_i = (h_i - \bar{h}) / \lVert h_i - \bar{h} \rVert$ with $\bar{h} = \frac{1}{|\mathcal{B}|} \sum_{i \in \mathcal{B}} h_i$, and standardise their cosines by the batch's off-diagonal mean $\mu_C$ and standard deviation $\delta_C$:

\begin{equation} \label{eq:content-sim}
  q_{ij} = \frac{\tilde{h}_i^\top \tilde{h}_j - \mu_C}{\delta_C}.
\end{equation}

The content expert adds $q_{ij}$ to the logit of Eq.~\ref{eq:logit}:
\begin{equation} \label{eq:poe-logit}
  \ell_{ij} = e^{t} \left( S_{ij} + \alpha\, q_{ij} \right) + b,
\end{equation}

where $\alpha > 0$ is a fixed weight in cosine units and the scale $e^{t}$ multiplying $\alpha q_{ij}$ receives no gradient. Since a sum of logits is a product of odds,

\begin{equation} \label{eq:poe-odds}
  \frac{\sigma(\ell_{ij})}{1 - \sigma(\ell_{ij})}
  = \underbrace{\exp\!\left( e^{t} S_{ij} + b \right)}_{\text{style expert}}
    \cdot
    \underbrace{\exp\!\left( e^{t} \alpha\, q_{ij} \right)}_{\text{content expert}},
\end{equation}

the loss of Eq.~\ref{eq:supsiglip} is minimised by the product of a style expert and a content expert~\citep{clark2019dont,he2019unlearn}. Through the gradient weights of Eq.~\ref{eq:siglip-grad}, the content expert redistributes the training signal: same-topic positives are already classified correctly by the expert and contribute little, whereas same-topic negatives (\textsc{ct} pairs) and cross-topic positives (\textsc{ac} pairs) are misclassified by it and dominate.

At inference the content expert is discarded, and documents are compared by $S_{ij}$ alone, avoiding further overhead.

Expressing $\alpha$ in cosine units keeps the balance between the two experts constant over training independently of the learnt scale. Had $\alpha$ been a fixed logit weight, the content expert's share would shrink as the learnt scale $e^{t}$ grows, and so would the expert's ability to absorb content; multiplying it by a stop-gradient $e^{t}$ also prevents the scale from being tuned to weaken the expert.

\textbf{Gated product of experts.}
The predictive value of the expert varies across corpora and documents. A single $\alpha$ hyper-parameter assumes that content explains authorship equally well everywhere, which is a domain-relative feature. We replace $\alpha$ by a per-pair weight $\alpha_{ij} = \alpha\,(r_i + r_j)/2$, where a learnt gate assigns each document a relative weight $r_i$ from inputs that do not depend on
$f_\theta$:
\begin{equation} \label{eq:gate}
  a_i = w^\top \tilde{h}_i + d_{k(i)} + \lambda\, n_i, \qquad
  r_i = \operatorname{clip}\!\left( \frac{\operatorname{softplus}(a_i)}{\bar{m}},\;
        \tfrac{1}{4},\; 4 \right),
\end{equation}
with $d_{k(i)}$ a learnt offset for the corpus of document $i$, $n_i$ its log token length centred on the batch, and $\bar{m}$ an exponential moving average (momentum $0.99$) of the batch mean of $\operatorname{softplus}(a)$. The gated logit is

\begin{equation} \label{eq:gpoe-logit}
  \ell_{ij} = e^{t} \left( S_{ij} + \alpha_{ij}\, q_{ij} \right) + b.
\end{equation}

Dividing by the running mean $\bar{m}$ pins the average weight to $\alpha$: the gate can reallocate the content expert between documents but cannot switch it off. Switching off is the cheapest way to lower the loss in a learnt mixin~\citep{clark2019dont}, a shortcut now removed by construction. Because the average runs across batches, and batches are drawn from a single corpus, corpora may still receive different average weights. The clip prevents the expert from concentrating on a few documents, and $w$, $d$ and $\lambda$ are initialised at zero, so training starts from the plain product of experts ($r_i = 1$).

\begin{figure}
    \centering
    \includegraphics[width=0.9\linewidth]{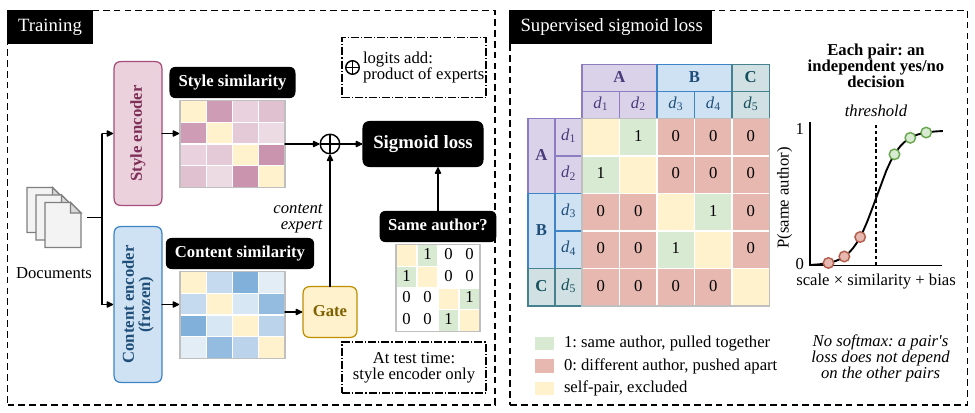}
    \caption{Visual explanation of gated product of experts under supervised sigmoid contrastive loss.}
    \label{fig:visual}
\end{figure}

The entire pipeline (from sigmoid to product of experts) is provided in Algorithm~\ref{alg:gpoe} and it's visualization is in Figure~\ref{fig:visual}.

\begin{algorithm}[t]
\caption{Sigmoid supervised contrastive loss with a gated content expert.}
\label{alg:gpoe}
\begin{lstlisting}[style=pycode]
# f: style encoder, g: frozen semantic encoder, x[n]: documents, y[n]: authors
# t, b: learnt scale and bias, alpha: expert weight, m: running mean of the gate

z = l2_normalize(f(x))
h = l2_normalize(g(x) - g(x).mean(0))
S, C = z @ z.T, h @ h.T
off = ~eye(n, dtype=bool)
q = (C - C[off].mean()) / C[off].std()

r = clip(softplus(gate(h, x)) / m, 1/4, 4)
A = alpha * (r[:, None] + r[None, :]) / 2

logits = exp(t) * (S + A * q) + b
labels = 2 * (y[:, None] == y[None, :]) - 1
loss = -log_sigmoid(labels * logits)[off].sum() / n
\end{lstlisting}
\end{algorithm}

\subsection{Scheduling for style sensitivity}
\label{sec:method:stylemetric}
We have already discussed the inherent conflict between style and authorship. With content reliance mitigated by the product of experts, the remaining tension is between authorship and style. The two targets disagree only on a specific set of pairs: documents by the same author in different styles, and style twins by different authors (Lemma 1). A ranking that satisfies authorship while keeping twins above strangers exists (Lemma 2), but any contrastive authorship loss treats twins and strangers alike; besides there is the issue of scarcity in style labelled datasets, which disallows massive dataset training. Empirically, style resolution peaks early and then erodes, a pattern also reported elsewhere in representation learning \citep{xue2023features,kornblith2021better}. Here we treat the style peak as a model-selection problem: we measure style during training on a held-out set (\cref{sec:method:stylemetric}) and stop at its peak (\cref{sec:method:stop}). Other solutions that target this specific problem may find success too, yet we have not found any.

\subsubsection{Tracking style degradation}
While authorship-centric metrics like pairwise AUC, clustering K or Recall@1 keep improving throughout validation for held-out authors -- even in held-out domains -- style sensitivity will degrade nonetheless (See Section~\ref{sec:results}). We assert that, for the initial period of contrastive learning, authorship and style are complementary objectives, thus when the model stops learning style it is usually at authorship cross-domain peak (as our results show). Thus, we opt to validate style separately.

\textbf{Held-out style set.}
Complementing our training dataset (See Section~\ref{sec:method:batch} for details) we use a non-overlapping small dataset to validate style sensitivity. The source contains 534 passages of 150--300 words (at most six per speech) drawn from 93 State of the Union and inaugural addresses given from 1945 onwards (\cref{app:styleset}) \citep{woolley_app}. Using an instruction tuned LLM (Qwen3.8-27B, FP8 checkpoint \texttt{Qwen/Qwen3.8-27B-FP8}; \citealp{qwen38}) we build rewrites of each passage of six families of discourse-level edits. Rewrites are documented in \cref{tab:stylegen}.

The base text is considered level 0. From there each family targets changes into one dimension; signed levels give the direction and strength of the edit. To consider a rewrite valid, it must: have at least $\ge$\,80\,\% of the source's content words (4+ letters, stop-words excluded), have 0.6--1.8$\times$ its word count and finish without truncation.

\begin{table}[t]
  \centering
  \small
  \caption{Held-out style set.}
  \label{tab:stylegen}
  \begin{tabular}{@{}lp{0.34\linewidth}p{0.25\linewidth}rr@{}}
    \toprule
    Family & Levels (requested edit) & Family-specific check & Sources & Rewrites \\
    \midrule
    Sentence segmentation & $-2$/$-1$: split into sentences of 5--9 / 8--14 words; $+1$/$+2$: merge into
      30--45 / 60+ words; same words, only boundaries and connectives change
      & mean sentence length strictly increasing over $-2,\dots,+2$ & 394 & 1{,}576 \\
    Rhetorical questions & 1: one statement; 2: about half; 3: nearly all turned into rhetorical questions
      & ``?'' count strictly increasing over 0--3 & 307 & 921 \\
    Layout & 1: one sentence per paragraph; 2: lead-in line plus a ``- '' list
      & 1: $\ge$\,3 more paragraphs; 2: $\ge$\,3 list lines & 525 & 1{,}050 \\
    Information order & 1: main point first, support after; original sentences reordered
      & $\ge$\,25\,\% of sentence pairs inverted & 230 & 230 \\
    Rhetorical figures & $-1$: remove anaphora, triads, parallelism; $+1$: add them, no new content
      & global checks only & 488 & 976 \\
    British spelling & 1: American $\to$ British spelling, nothing else changed
      & $\ge$\,2 words changed, all spelling variants, same word count & 197 & 197 \\
    \midrule
    \multicolumn{3}{@{}l}{Total: 6 families, 13 (family, level) styles} & 534 & 4{,}950 \\
    \bottomrule
  \end{tabular}
\end{table}

\textbf{Content-relative triplet accuracy.}
For a rewrite $x_m^{u}=\rho(x_m,u)$ of passage $x_m$ into style $u\in\mathcal{U}_{\mathrm{val}}$ (\cref{tab:stylegen}), with $\emb{m}^{u}=f_\theta(x_m^{u})$, positives are other passages in the same style, $\mathcal{P}_m^{u}=\{(m',u)\}_{m'\neq m}$, and negatives are the same passage in other styles, $\mathcal{N}_m^{u}=\{(m,u')\}_{u'\neq u}$ (kept rewrites only):

\begin{equation}
  W_m^{u} = \frac{1}{|\mathcal{P}_m^{u}|\,|\mathcal{N}_m^{u}|}
  \sum_{\mathcal{P}_m^{u}}\sum_{\mathcal{N}_m^{u}}
  \mathbb{1}\!\left[\cosim(\emb{m}^{u},\emb{m'}^{u}) > \cosim(\emb{m}^{u},\emb{m}^{u'})\right].
  \label{eq:winrate}
\end{equation}

Each indicator is an instance of Eq.~\ref{eq:style} whose content partner is itself a rewrite, so both sides have passed through $\rho$. We average over levels, then families, then the $M$ passages, giving the style win rate $W$, and compare checkpoints by the paired per-passage differences (standard error $\operatorname{sd}(\Delta)/\sqrt{M'}$, $M'=531$).

\textit{Why not shift consistency?} An obvious alternative asks whether the embedding moves in a consistent direction when the same edit is applied to different sources. We discarded it because it normalises away the size of each shift, so it rewards any consistent surface reaction to the edit, trained or not.

\subsubsection{A training schedule for style preservation}
\label{sec:method:stop}
We build on the warmup--stable--decay (WSD) schedule~\citep{hu2024minicpm,hagele2024scaling}. WSD splits training into three phases: a linear warm-up, a long stable phase at
constant learning rate, and a short final decay (typically $1-\sqrt{\cdot}$ to near zero over 10--20\,\% of the steps). The training decay is triggered at some future time, training length is not fixed. For typical language modelling that short decay accounts for most of the final loss gain. However, our loss optimization proves counterproductive to style sensitivity of authorship embeddings, thus we choose to simply skip it. Instead, we rely on the warmup and training phases alone.

After 500 warm-up steps the learning rate stays constant until the run stabilizes according to the $W$ style win-rate criteria. We keep each maximum $W$ until patience is consumed. The warmup phase is ignored, so a local maximum $W$ doesn't contaminate results. 

\subsection{Domain-aware batching}
\label{sec:method:batch}
In our previous work~\citep{huertastato2024star} we prioritised batch heterogeneity. STAR used batches of 16{,}384 documents (1{,}024 authors with 16 documents each), drawn in equal quarters from its four corpora (Gutenberg, Blog Authorship, Twitter and Reddit). Every batch therefore paired authors across domains: tweets against novel chapters, or blog posts against Reddit comments. Such pairs are easy negatives, because length, format and register already separate them without any reference to the author. Only about a quarter of each anchor's negatives came from its own domain, so the batch offered far fewer informative comparisons than its size suggests.

Following work that builds each batch from a single language~\citep{kim2025pcm}, we use \emph{domain-aware batching}: every training batch contains authors from a single corpus. Each corpus has its own register, conventions and quirks, so in-batch negatives cannot be separated by domain alone and the contrastive objective must rely on differences between authors. To keep every domain in training, the batches visit the corpora in a seeded random order in which each corpus receives the same number of batches, whatever its size. Every document is compared with documents of its own domain, and the model still sees every domain throughout training. At proxy scale, replacing domain-aware batches with mixed batches lowers held-out pair AUC by .041, profile MRR by .031 and conflict AUC by .068, each beyond the spread of the control seeds (\cref{tab:ablations}, \cref{sec:results:ablations}). The same arm raises the style win rate $W$ by .289. We do not read this as better style. With almost no same-corpus negatives, the model may learn corpus-level format contrasts such as layout and sentence length, which several rewrite families also change (\cref{tab:stylegen}); we have not tested this.

\subsubsection{Dataset upscale} 
To support this batching strategy, we train on 14 corpora, chosen for \textit{a)} many authors with more than 16 documents each, \textit{b)} minimize in-train domain overlap, and \textit{c)} open availability, for reproducibility. In total they contain 474{,}477 training authors and 55.6\,M documents. \cref{tab:datasets} gives the domain of each corpus and the reason for including it, and \cref{app:data} gives the processing details. The composite could grow in authors, but new
domains with a distinct format are hard to find\footnote{Some corpora are reduced: for arXiv we use only the abstracts, because the full texts exceed our storage capacity.}.

\begin{table}[htbp]
    \centering
    \footnotesize
    \caption{Training corpora and the role of each domain. Authors: training authors, i.e.\ those with more than 16 documents after filtering, excluding the 200 held-out validation authors of each corpus (200 authors with more than 16 documents, chosen by a fixed hash of their identifier). Docs/author: mean number of documents available per training author; each visit to an author samples 8 of them.}
    \begin{tabularx}{\textwidth}{p{3.3cm} p{1.8cm} r r X}
        \toprule
        Dataset & Domain & Authors & Docs/author & Explanation \\
        \midrule
        Million Authors Corpus~\citep{israeli2025million} -- English & Wikipedia & 40{,}454 & 113.7 & Article edits grouped by contributor, with wiki markup removed. Wikipedia is written in a neutral, descriptive tone and stands in for non-academic expository prose. \\
        Goodreads Reviews~\citep{wan2018item,wan2019spoiler} & Goodreads & 99{,}217 & 98.1 & Book reviews, covering informal discussion of media. Goodreads reviews tend to be longer and in a more educated register than reviews on similar platforms. \\
        Steam Reviews~\citep{kang2018self,pathak2017generating} & Steam & 4{,}178 & 31.3 & Video-game reviews grouped by Steam account ID; reviews posted under a display name only are dropped, because a display name can belong to many people. Informal commentary on media, in a younger and more colloquial register than Goodreads. \\
        Twitter 100M tweets~\citep{enryu2023twitter100m} & Twitter & 70{,}724 & 243.3 & Short-form posts in very informal language, with slang, emoji and misspellings. Mentions and URLs are masked. Twitter has closed its API, but this dataset remains available; a similar network such as Bluesky would fill the same role. \\
        Reddit TL;DR (Webis-TLDR-17~\citep{volske2017tldr}) & Reddit & 16{,}801 & 30.6 & Reddit posts and comments ending in a TL;DR, the Reddit data used by STAR~\citep{huertastato2024star}. Reddit comments are longer and more elaborate than posts on short-form networks, filling an intermediate register. \\
        Blog Authorship Corpus~\citep{schler2006effects} & Blogs & 5{,}398 & 70.3 & Personal blog posts: informal, first-person writing of medium length. The text is cleaned of the corpus' encoding artefacts, and posts shared under several bloggers are removed. \\
        Fanfiction.net Repack~\citep{fanfictiondotnet_repack} & Fanfiction.net & 59{,}571 & 35.2 & Millions of fictional works based on popular media, in a novel-like format at a larger scale and with a wider range of quality than published fiction. This may add easy negatives; we prioritised the number of authors. \\
        Gutenberg (chapters)~\citep{gerlach2020standardized} & Literature & 5{,}768 & 81.5 & Public-domain books split into chapters (one document per chapter), covering published, edited prose. An author's documents are drawn from as many of their books as possible, and edition artefacts are removed so that books cannot be matched by their typesetting. \\
        RealNews (from Hugging Face~\citep{zellers2019defending}) & News & 58{,}748 & 190.2 & News articles in journalistic style, grouped by byline. The byline is stripped and the author's name is masked in the text. \\
        Caselaw Access Project~\citep{cap2018} & Law & 20{,}197 & 219.5 & Signed court opinions, authored by a court and judge, with the header naming the judge stripped. Formal legal writing. \\
        Open ArXiv~\citep{clement2019arxiv} & ArXiv & 9{,}819 & 54.5 & Abstracts of scientific preprints, grouped by submitter, covering technical academic writing. Collective submitters such as collaborations and proceedings are excluded. \\
        Stack Exchange Preferences~\citep{h4stackexchange} & StackExchange & 81{,}164 & 39.7 & Questions from Stack Exchange sites, grouped by user within each site. These are informal but technical queries. \\
        Bluemoon Roleplay (from Hugging Face~\citep{bluemoon_roleplay_hf}) & Bluemoon & 677 & 336.2 & Messages from a niche role-playing forum, covering collaborative narrative conversation. \\
        YouTube transcripts (Common Pile~\citep{kandpal2025common}) & YouTube & 1{,}761 & 502.5 & Video transcripts grouped by channel, used instead of comments (which would overlap the other social-media corpora) to add speech-like text. Channel greetings and speech-recognition noise are removed. \\
        \midrule
        \textbf{Total} & & \textbf{474{,}477} & \textbf{117.2} & 55.6\,M documents in all. \\
        \bottomrule
    \end{tabularx}
    \label{tab:datasets}
\end{table}

\subsubsection{Addressing instability}
If data batches are pulled randomly from such diverse corpora, then the final resulting model is decided by the last dataset pulled. Evidently, this causes test-time instability, a side-effect to our domain-aware batching. To counteract this issue, we validate on an exponential moving average of the model's weights, updated after every optimiser step with a decay of $\beta = 0.99$:
\begin{equation} \label{eq:ema}
  \bar{\theta}_s = \beta\, \bar{\theta}_{s-1} + (1 - \beta)\, \theta_s .
\end{equation}
The average spans approximately $1/(1-\beta) = 100$ steps. Since batches visit the 14 corpora in a random order with equal shares, every corpus enters that window about seven times. $\theta$ is optimised while $\bar{\theta}$ is validated. The exported and released model is $\bar{\theta}$ at the step selected by the previous style-tracking policy.

\section{Experimental Setup}
\label{sec:validation}
We evaluate at two levels: internal and external. First, a held-out set of authors. While we measure them during training, as they are not used as a stopping criteria, they are still relevant test metrics. These held-out authors can be tracked across training steps to observe their evolution against the selection criteria.

To strain-test our generalization capabilities we use the official \steb{}~\citep{riverasoto2026steb} benchmark. This benchmark contains several datasets which allow us to compare ourselves with competitive models.

\subsection{Benchmark}
\label{sec:validation:steb}
\steb{} (Style Text Embedding Benchmark; \citealp{riverasoto2026steb}) evaluates our encoder as a frozen model against six task types which are summarized in \cref{tab:steb-tasks}. These tasks require little adjustment, evaluated over cosine differences of embeddings. The only exception is probing which requires a logistic-regression probe.

\begin{table}[t]
  \centering
  \small
  \caption{\textbf{\steb{} task types} \citep{riverasoto2026steb}. Items = scored (dataset, setting) pairs in the official preset, as counted in our scorer output.}
  \label{tab:steb-tasks}
  \begin{tabularx}{\linewidth}{@{}l X l r@{}}
    \toprule
    Task & What it asks of the embedding & Metric & Items \\
    \midrule
    Clustering            & k-means on the embeddings recovers style classes        & V-measure      & 52 \\
    All-to-all pair cls.  & same vs.\ different class over all pairs of documents   & AUC            & 23 \\
    Pre-defined pair cls. & verification on fixed pairs (e.g.\ PAN authorship)      & AUC            & 26 \\
    Order alignment       & texts ordered by a graded style dimension keep their order, also with distractors & distractor acc. & 11 \\
    Retrieval             & a query author's profile ranks its own target profile first & MRR        & 4 \\
    Probing               & a linear probe reads linguistic properties              & accuracy       & 4 \\
    \midrule
    \multicolumn{3}{@{}l}{Total} & 120 \\
    \bottomrule
  \end{tabularx}
\end{table}

Our target is authorship, adding style preservation as a secondary objective. We will evaluate on the full benchmark against the state of the art models in it, as well as our benchmarks.

\steb{} reports two aggregate scores:
\begin{itemize}
  \item \textbf{Operational} follows how the field has organised style tasks. Within each task, datasets are  grouped into \emph{redundancy clusters}, discovered from how similarly models rank on them; scores are averaged within each cluster, then across clusters, then across the six tasks. Redundant datasets therefore cannot dominate the average.
  \item \textbf{Definitional} scores the embedding against the definition of style of       \citet{wegmann2026survey}: the mean of three axes, \emph{Object of Study} (genre, register, time, demographics, dialect, idiolect), \emph{Linguistic Features} and \emph{Content Independence}.
\end{itemize}

Within these groups, the authorship-specific tasks are: all-to-all classification, predefined pair classification, retrieval and clustering. The most challenging is predefined pair classification, which has topic-controlled datasets designed for confounding models adversarially. All-to-all classification and clustering are particularly sensitive to topic, as many datasets are related to themes such as hate-speech.

\textbf{Protocol.} We run the official preset with each model's input truncated to 512 tokens, the length
used in training, and L2-normalised outputs.\footnote{Three datasets (\texttt{jigsaw\_toxicity\_pred},  \texttt{eWAVE}, \texttt{the\_pile}) are skipped, because the official scorer drops them for every model.} Because redundancy clusters are recomputed from the pool of scored models, adding a model changes every model's Operational score. We therefore score \textbf{one local model at a time} against the 42 public leaderboard models\footnote{\textit{Note about reproducibility}: The official STEB redundancy clustering means that reproducing the exact same scores require using the exact same model pool. We use the models existing at the time of writing (i.e November 2026)}. Within one such pool, \starone{} scores 50.12 Operational, against 50.46 on the public leaderboard; Definitional scores do not depend on the pool. For tables, we report the baselines existing in the benchmark as ranges, considering the different evaluations of our models.

\textbf{On contamination.} There comes a point in training a language model where heterogeneity has to be bought by using all available data, which rules out a fully zero-shot comparison on competitive benchmarks. For transparency we report the existing overlap in appendix \Cref{tab:contamination} in \cref{app:contamination}. Also, during reporting we list both overlapping and non-overlapping sets of results. 

\subsection{Held-out Authorship}
\label{sec:validation:heldout}
From each of the 14 training corpora we remove 200 authors before training and use them only for
evaluation, seeded across runs. Every run, ablation and proxy holds out the same 2{,}800 authors. Each held-out author contributes 16 documents (44{,}800 documents in total), processed exactly as training documents are.

Each dataset is scored separately, we report the macro-average of pooled 200 authors. Pooling all corpora would fill negatives with easy cross-domain pairs.

\textbf{Topic-controlled metrics.} We build an item-keyed set from the held-out authors of the corpora whose metadata identifies what each document is about (\cref{tab:conflict-set}). It contrasts \emph{same author, different item} pairs with \emph{different authors, same item} pairs. A corpus becomes part of the keyed conflict set only if its held-out authors provide at least 500 different-author same-item pairs and at least 100 authors with documents on two or more items. On this basis we exclude: Bluemoon, Caselaw, Million Authors, Gutenberg, Stack Exchange.

\begin{table}[t]
  \centering
  \small
  \caption{\textbf{Item-keyed conflict set} from held-out authors. Item = the shared content key. Coarse labels are not exact topic-matched examples, but an approximation.}
  \label{tab:conflict-set}
  \begin{tabular}{@{}l l r r r@{}}
    \toprule
    Corpus & Item key & Docs & Authors & Items \\
    \midrule
    Goodreads    & exact book            & 1{,}480 & 127 & 409 \\
    Steam        & exact game            & 1{,}504 & 135 & 321 \\
    Reddit TL;DR & subreddit (coarse)    & 1{,}490 & 175 & 305 \\
    arXiv        & category (coarse)     &     851 & 124 & 124 \\
    \midrule
    Total        &                       & 5{,}325 & 561 & 1{,}159 \\
    \bottomrule
  \end{tabular}
\end{table}

\subsection{Baselines}
\label{sec:validation:baselines}
For external and internal validation we use different sets of baselines. For \steb{}-level evaluation we use the 42 models in the leaderboard at the time of writing. For internal evaluation instead we pick pareto-optimal models in \steb{}, as well as a sample of close runner-ups in operational and definitional. \Cref{tab:baselines} lists the models we compare against.

\begin{table*}[t]
  \centering
  \small
  \setlength{\tabcolsep}{5pt}
  \caption{\textbf{Compared models.} Op./Def.\ = public \steb{} leaderboard scores (the per-pool values used in the results differ slightly in Op., \cref{sec:validation:steb})}
  \label{tab:baselines}
  \begin{tabularx}{\textwidth}{@{}l l >{\raggedright\arraybackslash}X >{\raggedright\arraybackslash}X r r@{}}
    \toprule
    Model & Backbone & Objective & Training data & Op. & Def. \\
    \midrule
    \multicolumn{6}{@{}l}{\textit{Authorship representations}} \\
    \starone{} \citep{huertastato2024star}      & RoBERTa-large    & SupCon (authorship)
      & Blog, Gutenberg, Twitter, Reddit TL;DR & 50.46 & 45.42 \\
    LUAR-CRUD \citep{riverasoto2021luar}        & DistilRoBERTa    & SupCon over episodes
      & Reddit (Pushshift, 5M users, 2015--19) & 50.39 & 43.81 \\
    LUAR-MUD \citep{riverasoto2021luar}         & DistilRoBERTa    & as above
      & Reddit (Million User Dataset)          & 50.25 & 44.46 \\
    LUSR \citep{riverasoto2026lusr}             & RoBERTa-base$^\ddagger$ & paraphrase inversion (no author labels)
      & Reddit (MUD subset, 63k users)         & \best{51.33} & 51.95 \\
    \addlinespace
    \multicolumn{6}{@{}l}{\textit{Content-independent style representations}} \\
    StyleDistance \citep{patel2025styledistance} & RoBERTa-base    & triplet, synthetic parallel pairs
      & SynthSTEL + Style-Embedding's Reddit data & 48.92 & \best{56.40} \\
    StyleDistance (synthetic only)              & RoBERTa-base     & as above
      & SynthSTEL only                         & 43.11 & 54.47 \\
    Style-Embedding \citep{wegmann2022same}     & RoBERTa-base     & triplet (same author), topic-controlled negatives
      & Reddit                                 & 45.06 & 48.90 \\
    \addlinespace
    \multicolumn{6}{@{}l}{\textit{Reference encoders (untrained for style)}} \\
    ModernBERT-large \citep{warner2025modernbert} & ---            & none (our backbone)
      & ---                                    & 44.77 & 43.94 \\
    Qwen3-Embedding-8B \citep{zhang2025qwen3embedding} & Qwen3-8B  & semantic similarity (our expert)
      & ---                                    & 34.65$^\dagger$ & 38.75$^\dagger$ \\
    \bottomrule
  \end{tabularx}
  \\[3pt]
  \parbox{\textwidth}{\footnotesize
  $^\dagger$\steb{}'s causal-model wrapper pools the wrong token for left-padded batches; this leaderboard row understates the model. Our expert uses a corrected wrapper.
  $^\ddagger$The released checkpoint (\texttt{rrivera1849/LUSR}, the one \steb{} scores) is RoBERTa-base-sized;
  its paper reports initialisation from RoBERTa-large.}
\end{table*}

\subsection{Metrics}
\label{sec:validation:metrics}
We evaluate our models on STEB metrics, as well as the keyed conflict AUC and style winrate $W$. This includes Pair AUC, k-means V, Profile MRR and Conflict AUC. More details are provided in \cref{app:metrics}

\subsection{Ablations}
\label{sec:validation:ablations}

We separate the ablations into two levels. The first compares \modelname{} with \starone{} at proxy scale due to time constraints. The second removes the components of \modelname{} at full size.

\begin{itemize}
  \item \textbf{Proxy scale: from \starone{} to \modelname{}.} Proxy runs keep the full recipe but use a batch   eight times smaller, 128 documents (16 authors $\times$ 8). The learning rate is scaled by $1/\sqrt{8}$ and the warm-up is cut to 50 steps (\cref{tab:hparams}). Document length (512 tokens) and embedding size (1{,}024) are unchanged. Every arm trains for a fixed 1{,}000 steps without learning-rate decay, and its model is the EMA checkpoint at step 1{,}000. There is no style degradation in this period, so authorship can be examined as-is. Each arm starts from the gated-PoE control and changes one factor, in most cases replacing our choice with \starone{}'s:
  \begin{itemize}
    \item \emph{Control.} Gated PoE, trained with seeds 43, 44 and 45. The spread of the three seeds is the
    noise floor against which every other arm is read (\cref{tab:ablations}).
    \item \emph{Backbone.} RoBERTa-large, the backbone of \starone{}, and DeBERTa-v3-large (Top \steb{} model), each in place of
    ModernBERT-large. Both run on padded instead of packed batches.
    \item \emph{Batch composition.} \starone{} mixed its four corpora in every batch, a quarter each. In the uniform arm every training corpus appears in every batch with one author, and the two remaining authors rotate over the corpora. The control draws each batch from a single corpus. With 16 authors over 14 corpora, the uniform arm has almost no negatives from the same corpus, so it mixes more than \starone{} did. 
    \item \emph{Loss.} The SupCon of \starone{}, over cosine logits at a fixed scale, in place of the sigmoid loss.
    \item \emph{Content expert.} all-MiniLM-L6-v2 in place of Qwen3-Embedding-8B, with the same weight $\alpha'{=}0.1$ and the same gate.
    \item \emph{No expert.} We compare the proxy gap between control and non-expert with the full-size gap, to check that the proxy ranks the expert the way full-size training does.
    \item \emph{Content masking instead of the expert.} The no-expert arm trained with probabilistic content masking
    (PCM; \citealp{kim2025pcm}), which removes content from the input. Included to test the ability of PCM to decouple content when compared against PoE and gated PoE. \citet{kim2025pcm} counted frequencies over the training corpus. We count them for every training batch, each token outside the 300 most frequent tokens of that batch is replaced by the mask token with probability 0.2, so mostly topical, low-frequency words are hidden (6.6--9.1\,\% of all tokens on our batches). Validation text is never masked.
  \end{itemize}
  The proxy arms are compared on the held-out validation set \cref{sec:validation:heldout}): authorship   AUC, k-means V-measure, profile MRR, conflict AUC and the style win rate $W$. They are not scored on \steb{}.

  \item \textbf{Full size: the components of \modelname{}.} Three arms share the full configuration and data except for the content expert. \emph{Bare} has no expert. \emph{PoE} adds the expert with a fixed weight $\alpha'{=}0.1$. \emph{Gated PoE} (\modelname{}) reweights the expert per document with its gate (\cref{eq:gate}). Each arm is trained once with seed 43, stopped at style peak
  (See \cref{sec:method:stop}). Scoring is performed on held-out authors and  \steb{}.
\end{itemize}

\textbf{Seeds and uncertainty.} Each full-size arm is trained once, with seed 43; differences between them are single-run differences. For $W$ we report paired standard errors across the 531 passages. At proxy scale (\cref{app:hparams}) the control is repeated with seeds 43, 44 and 45, and an ablation counts only if its difference from the control exceeds the spread of these three seeds. \steb{} scores are single evaluations.

\subsection{Style-enhancing}
\label{sec:validation:lens}

To test whether the style that erodes during training is lost or only attenuated (Q4), we apply a fixed linear lens to a trained model's embedding. The lens role is to amplify directions that the model already uses to encode surface-style edits. We call it \textbf{EL-0} (edit lens).

We take $n{=}308$ short snippets from 13 of the training corpora (24 per corpus, the first sentences up to about 200 characters. Each snippet is rewritten by five simple rule-based edits $T_e$: lowercasing
the whole text, deleting punctuation, ending every sentence with ``!!!'', elongating vowels (one vowel repeated four times in about a quarter of the words) and prefixing every sentence with a discourse marker (\textit{honestly}, \textit{like}, \textit{tbh}, \textit{well}).

With $\hat{\mathbf{z}} = \mathbf{z}/\lVert\mathbf{z}\rVert$ the unit embedding of the evaluated model, each edit gives a displacement 

\begin{equation}
  \mathbf{d}_{x,e} = \hat{\mathbf{z}}(T_e x) - \hat{\mathbf{z}}(x),
  \label{eq:edit-disp}
\end{equation}

and $Q \in \mathbb{R}^{d\times k}$ collects the top-$k$ eigenvectors of their second moment $\sum_{x,e} \mathbf{d}_{x,e}\mathbf{d}_{x,e}^{\top}$ ($5n = 1{,}540$ displacements, $k{=}16$).

\textbf{Lens.} The lens scales the component of an embedding inside $\operatorname{span}(Q)$ by $1+g$ and leaves the orthogonal complement unchanged:

\begin{equation}
  \mathbf{z}' = M\mathbf{z}, \qquad M = I + g\,QQ^{\top}, \qquad g = 0.5 .
  \label{eq:lens}
\end{equation}

Because the model L2-normalises after its output projection, and $\hat{\mathbf{z}}$ and $\mathbf{z}$ differ only by a positive scale, applying $M$ before or after normalisation gives the same unit vector. We therefore fold $M$ into the weight and bias of the output projection, so the lensed model is an ordinary export with the
same architecture, evaluated with exactly the same protocol as the model (\cref{sec:validation:steb}). $Q$ is recomputed for every model, from that model's own embeddings. 

Because the directions come from casing, punctuation and discourse-marker edits, a gain under the lens shows that this kind of style remains linearly present in the embedding, not that every style dimension does.

\textbf{A warning on lens usage.} The five edits are generic surface manipulations: they share no family with the held-out style set used for selection (\cref{tab:stylegen}). The lens plays no role in training or checkpoint selection. However, SynthSTEL\_feature edits overlap with capitalisation and punctuation contrasts, which lowercasing, punctuation deletion and ``!!!'' also produce.

\section{Results}
\label{sec:results}
\begin{figure}
    \centering
    \includegraphics[width=0.9\linewidth]{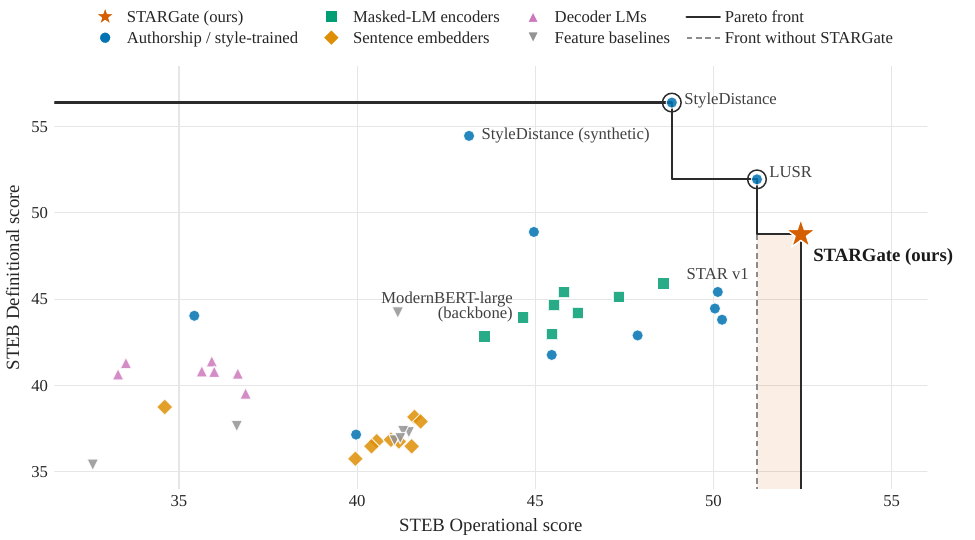}
    \caption{\textbf{\modelname{} extends the \steb{} Pareto front at its Operational end.} Operational against Definitional score for the 43 models of one scoring pool (the 42 leaderboard models plus \modelname{}); Operational clusters are recomputed per pool, so scores can differ slightly from the public leaderboard. Colour and marker give the model family; ringed points lie on the front. \textit{Solid line}: Pareto front; \textit{dashed}: the front without \modelname{}; \textit{shaded}: the region that only \modelname{} dominates. Authorship models sit at high Operational, style models at high Definitional.}
    \label{fig:pareto}
\end{figure}

We report our results here, with a highlight of \steb{}'s Pareto-front of Operational vs Definitional. \modelname{} extends at operational Operational end (\cref{fig:pareto}) while keeping fifth Definitional score (48.76). It does not dominate either model on the rest of the front: LUSR keeps a Definitional lead of 3.19 points and StyleDistance one of 7.64. The region the front gains (shaded) contains no other model, so \modelname{} joins the front because no model has a higher Operational score, not because it beats a style-trained model on both axes. Against its own lineage it gains on both axes: $+$2.33 Operational and $+$3.34 Definitional over \starone{}, and $+$7.79 and $+$4.82 over its untrained backbone. The figure also shows how the field splits: authorship models (LUAR, \starone{}) reach high Operational but middling Definitional scores, and style models (StyleDistance and its synthetic-only variant, Style-Embedding) the reverse. Only LUSR and \modelname{} exceed 50 Operational and 48 Definitional.

\subsection{Authorship Keeps Improving While Style Erodes}
\label{sec:results:tradeoff}

\begin{figure*}[t]
  \centering
  \includegraphics[width=\textwidth]{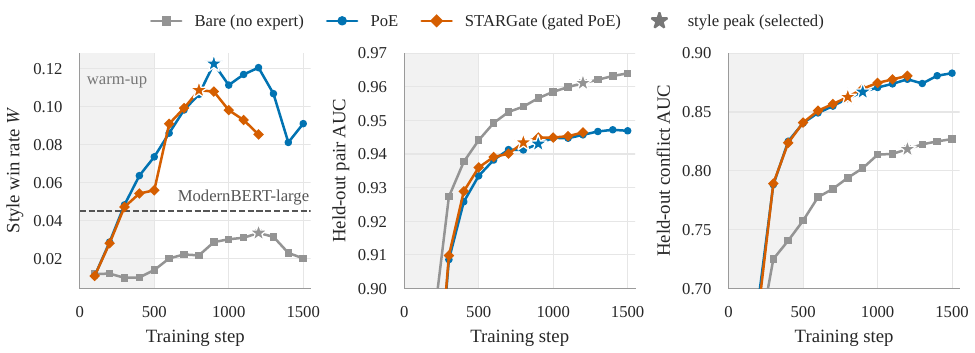}
  \caption{\textbf{Style rises, peaks and erodes while authorship keeps improving.} Held-out style win rate $W$ (left), held-out pair AUC (centre) and held-out conflict AUC (right) during full-size training, one seed per arm. Stars model selection (maximum $W$ after the 500-step warm-up, shaded); each run stops after three validations below peak. Dashed: $W$ of the untrained backbone. Steps 100 and 200 lie below the plotted range of the centre and right panels (step 100: AUC $.77$--$.79$, conflict $.53$).}
  \label{fig:tradeoff}
\end{figure*}

In both expert arms the style win rate $W$ starts far below the untrained backbone, overtakes it during the warm-up and peaks at more than twice its level. After the peak, $W$ falls, while held-out authorship keeps improving (\cref{fig:tradeoff}, \cref{tab:converge}).

\textbf{Style peak is a plateau.} Successive checkpoints of one run differ in $W$ by an order of magnitude more than the paired standard error of a single comparison. \poe{}'s decline is not monotone either. The variation comes from training, not from the style set.

\textbf{Without the expert, authorship training removes style too.} The bare arm's $W$ falls during the warm-up and never climbs back to the untrained backbone: authorship labels alone leave the embedding less sensitive to style than no training at all. Its curve still rises, peaks and erodes with the same shape as the expert arms, from a lower level. Erosion comes with the authorship objective, in every arm; the expert raises the level from which it starts.

\textbf{Authorship keeps improving content conflicts.} Pair AUC saturates around the peak, while conflict AUC gains several times as much over the same steps, in all three arms. The late training signal goes to ranking the same author on another item above another author on the same item, and $W$ falls while it does. We read this as the objective spending style resolution on hard authorship pairs, the style twins of Lemma~1. No authorship-based stopping rule would have stopped these runs, because pair AUC, profile MRR and conflict AUC are all still rising at the stop (\cref{tab:converge}). $k$-means V is the only held-out metric that falls after the peak, and only in \poe{} and the bare arm.

\begin{table*}[t]
  \centering
  \small
  \setlength{\tabcolsep}{4.2pt}
  \caption{\textbf{Past the style peak, held-out authorship keeps improving while style falls.} Each arm at its selected checkpoint (peak of $W$) and at the checkpoint where training stopped.}
  \label{tab:converge}
  \begin{tabular}{@{}l l c cccc ccccc@{}}
    \toprule
    & & & \multicolumn{4}{c}{Held-out authors} & \multicolumn{5}{c}{\steb{}} \\
    \cmidrule(lr){4-7} \cmidrule(l){8-12}
    Arm & Checkpoint & $W$ & Pair AUC & V & MRR & Conflict & Op. & Def. & PD-pairs & Order al. & CI \\
    \midrule
    Bare (no expert) & peak (s1200) & .034 & .961 & .726 & .993 & .818 & 51.19 & 45.62 & 74.31 & 22.28 & 10.88 \\
                     & stop (s1500) & .020 & .964 & .702 & .995 & .827 & 51.42 & 45.31 & 74.59 & 21.61 & 10.07 \\
    \addlinespace
    \poe{}           & peak (s900)  & .123 & .943 & .659 & .987 & .867 & 52.15 & 48.90 & 76.60 & 27.41 & 19.46 \\
                     & stop (s1500) & .091 & .947 & .648 & .989 & .883 & 51.76 & 48.28 & 77.19 & 26.11 & 17.86 \\
    \addlinespace
    \modelname{}     & peak (s800)  & .109 & .943 & .650 & .988 & .863 & 52.45 & 48.76 & 76.21 & 27.28 & 18.56 \\
                     & stop (s1200) & .085 & .946 & .665 & .989 & .881 & 52.41 & 48.44 & 77.12 & 26.16 & 17.64 \\
    \bottomrule
  \end{tabular}
\end{table*}

\textbf{Trading pair AUC for conflict AUC and style.} From early training on, the bare arm has the higher pair AUC and the expert arms the higher conflict AUC, and the curves never cross. The conflict gap is wide enough that the bare arm finishes below where the expert arms stand at the end of the warm-up. The two expert arms are indistinguishable in authorship throughout; in $W$ they differ only by less than the checkpoint-to-checkpoint variation of one run.

\textbf{\steb{} agreement.} From peak to stop, order alignment, content independence and the Definitional score fall in all three arms, while pre-defined pair classification rises in all three (\cref{tab:converge}). The Operational score barely moves: $-$.39 for \poe{}, $-$.04 for \modelname{} and $+$.23 for the bare arm.

\begin{figure*}[t]
  \centering
  \includegraphics[width=\textwidth]{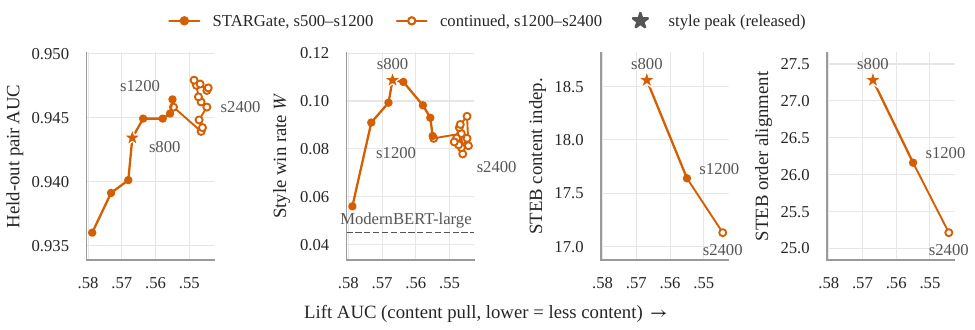}
  \caption{\textbf{Training decouples content but does not recover style.} Held-out pair AUC keeps rising while lift keeps falling. \steb{} content independence and order alignment fall at every scored checkpoint (single evaluations). Lower Lift AUC is better.}
  \label{fig:longrun}
\end{figure*}

\textbf{Training on lowers content pull but never regains lost style.} We continued \modelname{} from its stop at a constant learning rate, without decay (\cref{fig:longrun}). Content reliance (lift) keeps falling for a few hundred steps and then plateaus, and pair AUC with it; conflict AUC is the only held-out authorship metric that keeps rising. $W$ stays flat with no trend: the continuation neither recovers the style lost after the peak nor erodes it further on our style set.

Two readings follow from the figure. First, $W$ is not a proxy for content removal: before the peak it rises while lift falls, after the peak it falls while lift keeps falling. Second, lower content pull on held-out authors comes with \emph{lower} \steb{} content independence, not higher; content independence falls at every scored checkpoint of the continuation. We think this is because \steb{}'s content independence rewards sensitivity to style when content is held fixed, which erodes, rather than insensitivity to content, which improves. This remains untested.

\subsection{Stopping at the Style Peak Tops \steb{} Operational}
\label{sec:results:bench}
The style-peak checkpoint of \modelname{} has the best Operational score of the 43 scored models and the fifth Definitional score, behind StyleDistance, its synthetic-only variant, LUSR and Style-Embedding (\cref{tab:steb}; full disclosure in \cref{app:steb}).

\begin{table*}[t]
  \centering
  \small
  \setlength{\tabcolsep}{4.2pt}
  \caption{\textbf{\steb{} results.} The style-peak \modelname{} checkpoint has the best Operational score of the
  43 scored models; its gains over \starone{} come from pre-defined pair classification, retrieval and order
  alignment. Best in \best{bold}, second \second{underlined} (pool-independent columns only). $^\dagger$training
  data overlaps part of \steb{} (\cref{tab:contamination}).}
  \label{tab:steb}
  \begin{tabular}{@{}l cccccc c ccc@{}}
    \toprule
    & \multicolumn{6}{c}{Task family (Operational components)} & & \multicolumn{3}{c}{Definitional} \\
    \cmidrule(lr){2-7} \cmidrule(l){9-11}
    Model & Clust.$^\S$ & A2A$^\S$ & PD-pairs & Order al. & Retr. & Probing & Operational & Obj.\ Study & CI & Score \\
    \midrule
    ModernBERT-large (raw)       & 18.44 & 58.20 & 64.56 & 20.56 & 52.17 & 54.06 & 44.59--44.90 & 48.08 & 10.35 & 43.94 \\
    Style-Embedding$^\dagger$    & 14.72 & 57.56 & 65.26 & 33.81 & 45.87 & 52.54 & 44.86--45.17 & 48.55 & \second{32.31} & 48.90 \\
    StyleDistance$^\dagger$                & 17.87 & 57.84 & 65.77 & \best{44.02} & 49.61 & \second{57.87} & 48.75--49.06 & 50.97 & \best{44.23} & \best{56.40} \\
    LUAR-MUD$^\dagger$           & 20.91 & 59.67 & 70.12 & 20.81 & \second{75.67} & 53.04 & 49.95--50.36 & 51.60 & 11.29 & 44.46 \\
    LUAR-CRUD$^\dagger$          & 20.58 & 58.72 & 70.98 & 19.80 & \best{77.64} & 53.75 & 50.12--50.49 & 50.49 & 10.57 & 43.81 \\
    \starone{}$^\dagger$         & 25.85 & 61.38 & 72.71 & 23.93 & 66.96 & 49.86 & 49.88--50.49 & 54.53 & 14.08 & 45.42 \\
    LUSR$^\dagger$               & 22.06 & 59.51 & 68.03 & \second{33.87} & 65.37 & \best{58.48} & 51.15--51.51 & 54.48 & 27.87 & \second{51.95} \\
    \midrule
    \oursrow Bare (no expert)$^\dagger$ & 22.76 & 65.59 & 74.31 & 22.28 & 70.77 & 51.46 & 51.19 & 54.81 & 10.88 & 45.62 \\
    \oursrow \poe{}$^\dagger$           & 22.44 & 60.90 & \best{76.60} & 27.41 & 74.78 & 50.79 & \second{52.15} & \best{56.64} & 19.46 & 48.90 \\
    \oursrow \modelname{} (style peak)$^\dagger$ & 24.36 & 60.78 & \second{76.21} & 27.28 & 74.96 & 51.13 & \best{52.45} & \second{56.47} & 18.56 & 48.76 \\
    \bottomrule
  \end{tabular}
  \\[3pt]
  \parbox{\textwidth}{\footnotesize
  $^\S$Clustering and all-to-all pair classification are averaged over redundancy clusters recomputed for each scoring pool; each of our rows comes from its own pool (the 42 leaderboard models plus that model), baseline rows from the individual \modelname{} pool, so these two columns are comparable only within a row's pool. Baseline Operational is the range over our three pools.}
\end{table*}

\textbf{Erosion redistributes \steb{} score, what authorship gains, style loses.} From peak to stop, in all three arms, the style-side scores (order alignment, content independence, and with them the Definitional score) fall while pre-defined pair classification rises (\cref{tab:converge}). Continuing to s2400 extends the same pattern and adds retrieval to the rising side (\cref{fig:longrun}). The two sides cancel in the Operational average, which stays so flat that s2400 would still rank first in its pool. The stop does not create the Operational lead, then. An aggregate that averages authorship and style tasks is blind to the trade-off of \cref{sec:results:tradeoff}; only its components see it. Stopping at the peak is a choice of which embedding to release, a few points on \steb{}'s authorship tasks for its style scores, not a free gain.

\textbf{Gains over \starone{} are largest where content helps least.} In the shared pool, \modelname{} gains on pre-defined pair classification, order alignment, retrieval and probing, loses slightly on clustering and all-to-all pair classification, and is ahead on about two thirds of the graded items. Its largest authorship gain is on the hardest, least content-entangled verification pairs (\cref{sec:results:conflict}). On the Definitional axes it gains on Dialect, Idiolect, content independence and Time, and loses on Demographics and Genre.

\textbf{The clustering loss is concentrated, not general.} It sits in a handful of items: the three DetectRL attack sets, which are bimodal across all models (a model either clusters them almost perfectly or almost not at all), and the Blog gender item. The DetectRL sets also make up \steb{}'s adversarial machine-text detection score, which is \modelname{}'s clearest weakness against both \starone{} and LUSR. This is pictured in \cref{app:steb}.

\textbf{Against LUSR the profile is complementary.} \modelname{} leads on pre-defined pair classification, retrieval, clustering and all-to-all pair classification; LUSR leads on order alignment, probing and content independence. \modelname{} ranks first on Operational because the families it leads carry more weight in that average, not because it improves on every family. Its content independence remains far below that of the style-trained models. Every row of ours, and most baselines, overlap part of \steb{}'s data (\cref{tab:contamination}).

\subsection{Achieving Content-Robust Authorship with Style Preservation}\label{sec:results:conflict}
The content expert lets \modelname{} win content conflicts at the level of the style models while keeping the authorship accuracy of an authorship model. Two independent measurements agree: item-keyed conflicts on our held-out authors (\cref{tab:conflict}) and \steb{}'s verification pairs graded by content entanglement (\cref{tab:content-robust}).

\begin{table}[t]
  \centering
  \small
  \setlength{\tabcolsep}{4pt}
  \caption{\textbf{Content conflicts on held-out authors.} \textit{Neutral}: same-author vs different-author pairs with no
  item constraint; \textit{Conflict}: same author on different items vs different authors on the same item; \textit{Lift}: how
  much sharing an item alone separates pairs (0.5 = no content pull).}
  \label{tab:conflict}
  \begin{tabular}{@{}l cccc@{}}
    \toprule
    Model & Neutral & Conflict & Lift$\downarrow$ & Pair AUC \\
    \midrule
    ModernBERT-large (raw)          & .677 & .582 & .597 & .754 \\
    Qwen3-Embedding-8B (content)    & .650 & .278 & .845 & .791 \\
    Style-Embedding$^\dagger$       & .738 & .714 & .526 & .710 \\
    StyleDistance                   & .742 & .711 & .538 & .704 \\
    LUAR-MUD$^\dagger$              & .794 & .714 & .603 & .805 \\
    LUAR-CRUD$^\dagger$             & .769 & .694 & .591 & .781 \\
    \starone{}$^\dagger$            & .839 & .742 & .627 & .877 \\
    LUSR$^\dagger$                  & .713 & .676 & .549 & .734 \\
    \midrule
    \oursrow Bare (no expert)$^\dagger$ & .922 & .818 & .663 & .961 \\
    \oursrow \poe{}$^\dagger$ & .907 & .867 & .560 & .943 \\
    \oursrow \modelname{}$^\dagger$ & .908 & .863 & .567 & .943 \\
    \bottomrule
  \end{tabular}
  \\[2pt]
  {\footnotesize $^\dagger$trained on Reddit; the Reddit TL;DR part of the conflict set overlaps its training data (for our models, the same corpus but disjoint authors).}
\end{table}

\textbf{On held-out authors, models fall into three groups.} The frozen content encoder separates authors better than the untrained backbone, both LUAR models and every style model, which confirms that topic choice is part of an author's signal. Yet it ranks conflicts far below chance: it prefers different authors on the same item to the same author on different items. The style models barely react to shared items, with lift close to the 0.5 of no content pull and conflict close to neutral, but separate authors weakly. The authorship models separate authors better and lose clearly from neutral to conflict. Our bare arm is the extreme of this last group: the strongest author separation of any model and the highest content pull of any trained model. Without the expert, more authorship training means more reliance on content.

\textbf{The expert moves the model out of this trade-off.} With it, content pull falls below the untrained backbone and every authorship model, close to the style models. Conflict AUC becomes the highest of any model. Its drop from neutral to conflict is the smallest among the authorship models. Against the bare arm, it removes more than half of the content pull above chance for a small loss in pair AUC. Part of the lead over \starone{} does not come from the expert, since even the bare arm beats \starone{} on conflicts. These held-out authors come from our own training corpora, so they are in-domain for our models and out-of-domain for the baselines; the comparison between our arms is the clean one.

\begin{table*}[t]
  \centering
  \small
  \setlength{\tabcolsep}{5pt}
  \caption{\textbf{Authorship tasks of \steb{} by content entanglement.} Authorship verification on pairs that are possibly (Easy), less (Medium) or least (Hard) content-entangled, and authorship retrieval (MRR). Best in \best{bold}, second \second{underlined};
  }
  \label{tab:content-robust}
  \begin{tabular}{@{}l cccc c@{}}
    \toprule
    & \multicolumn{4}{c}{Authorship verification (AUC)} & Authorship \\
    \cmidrule(lr){2-5}
    Model & Overall & Easy & Medium & Hard & retrieval (MRR) \\
    \midrule
    ModernBERT-large (raw)          & 68.10 & 85.02 & 64.09 & 50.75 & 52.17 \\
    Qwen3-Embedding-8B (content)$^*$ & 52.75 & 62.78 & 52.41 & 47.54 & 35.17 \\
    Style-Embedding$^\dagger$       & 71.57 & 79.39 & 70.74 & 65.56 & 45.87 \\
    StyleDistance$^\dagger$         & 70.44 & 75.52 & 69.17 & 62.18 & 49.61 \\
    LUAR-MUD$^\dagger$              & 76.54 & 86.84 & 73.62 & 61.10 & \second{75.67} \\
    LUAR-CRUD$^\dagger$             & 76.35 & 86.60 & 75.92 & 61.23 & \best{77.64} \\
    \starone{}$^\dagger$            & 77.52 & 88.37 & 76.02 & 58.26 & 66.96 \\
    LUSR$^\dagger$                  & 73.97 & 84.04 & 70.42 & 62.79 & 65.37 \\
    \midrule
    \oursrow Bare (no expert)$^\dagger$          & 79.00 & \best{92.44} & \best{79.15} & 57.56 & 70.77 \\
    \oursrow \poe{}$^\dagger$                    & \best{82.20} & 91.19 & 78.80 & \best{67.04} & 74.78 \\
    \oursrow \modelname{} (style peak)$^\dagger$ & \second{81.85} & \second{91.41} & \second{79.03} & \second{66.50} & 74.96 \\
    \bottomrule
  \end{tabular}
  \\[2pt]
  {\footnotesize $^\dagger$trained on Reddit, the source of the PAN 2023--2025 pairs. \\
  $^*$\steb{}'s causal-model wrapper pools the wrong token for left-padded batches; this row understates the model (\cref{tab:baselines}).}
\end{table*}

\textbf{\steb{} shows the same pattern on its own pairs.}\footnote{The content-only row cannot serve as a reference here, because \steb{}'s wrapper pools the wrong token for this model (\cref{tab:baselines}).} \steb{} grades its authorship verification pairs, taken from the PAN 2022--2026 style-change tasks, as possibly (Easy), less (Medium) or least (Hard) content-entangled (\cref{tab:content-robust}). All models lose accuracy from Easy to Hard, with loss size related to content reliance: the style models lose least, \starone{} more, and the bare arm most of all. The bare arm is the best model on Easy and Medium and the worst trained style or authorship model on Hard. Adding the expert turns that into the best Hard score of all models for about one point on Easy, and makes \poe{} and \modelname{} the best two models on the overall verification score. The expert also raises authorship retrieval, which stays below the two LUAR models.

\textbf{Winning conflicts comes with the style gain.} The arms that win conflicts are the same arms with the higher style win rate and \steb{} content independence (\cref{tab:arms}). The expert buys style and conflict with a small loss of held-out pair AUC. All our rows train on the sources of \steb{}'s PAN pairs (Reddit, Stack Exchange and FanFiction), and \starone{}, LUAR, LUSR and Style-Embedding on Reddit, so neither table is free of overlap (\cref{tab:contamination}).

\textbf{Without the expert, conflict still raises.} Comparing the bare model against baselines (\cref{tab:conflict}), it tops conflict AUC too, even on overlapping sets. While there's a steep drop from \poe{}-like models, it does not reflect on other methods. This follows \cref{tab:content-robust} too, where, despite being the worst authorship model on Hard challenges, it tops Medium difficulty and still ranks above \starone{}. As with \starone{}, despite not being controlled for content, it still performs quite above embedding models even on Hard settings.

\subsection{Ablations: Switching Components Trade Trade Authorship and Style}
\label{sec:results:ablations}
Full-sized ablations that justify decisions against \starone{} are documented in \cref{tab:arms}. Proxies are evaluated under \cref{tab:ablations}. The three-seed run mark the noise floor for all ablations at twice the standard deviation.

\begin{table*}[t]
  \centering
  \small
  \setlength{\tabcolsep}{4.5pt}
  \caption{\textbf{Full-size arms.} The content expert trades held-out
  authorship for style: lowers pair AUC and clustering but raises conflict AUC, the style win rate and both \steb{} scores.}
  \label{tab:arms}
  \begin{tabular}{@{}l cc c cccc ccc@{}}
    \toprule
    & \multicolumn{3}{c}{Style win rate $W$} & \multicolumn{4}{c}{Held-out authors} & \multicolumn{3}{c}{\steb{}} \\
    \cmidrule(lr){2-4} \cmidrule(lr){5-8} \cmidrule(l){9-11}
    Arm & Peak step & Peak & At stop & Pair AUC & $k$-means V & Profile MRR & Conflict AUC & Op. & Def. & CI \\
    \midrule
    Bare (no expert)        & 1{,}200 & .034 & .020 {\scriptsize(s1500)} & \best{.961} & \best{.726} & \best{.993} & .818 & 51.19 & 45.62 & 10.88 \\
    + content expert (\poe{}) &   900 & \best{.123} & .091 {\scriptsize(s1500)} & .943 & .659 & .987 & \best{.867} & 52.15 & \best{48.90} & \best{19.46} \\
    + gate (\modelname{})   &   800 & .109 & .085 {\scriptsize(s1200)} & .943 & .650 & .988 & .863 & \best{52.45} & 48.76 & 18.56 \\
    \bottomrule
  \end{tabular}
\end{table*}

\textbf{The gate helps explain, not gain.} Gated and ungated \poe{} do not differ on any metric by more than the variation between checkpoints of one run. We keep the gate for its interpretable view of content decoupling during training (\cref{app:gate}) and its slightly higher Operational score, a choice made post hoc.

\begin{figure*}[t]
  \centering
  \includegraphics[width=\textwidth]{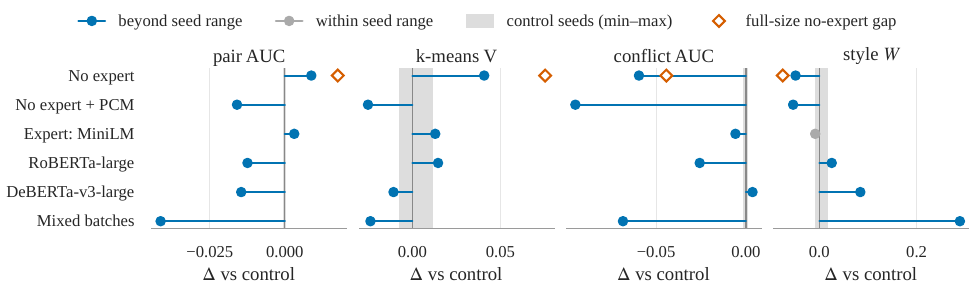}
  \caption{\textbf{Proxy ablations against the seed floor.} Difference from the gated-\poe{} control at step 1{,}000 ($B{=}128$), on held-out authors. \textit{Grey band}: range of the three control seeds; blue: outside it. \textit{Open diamonds}: the same no-expert gap at full size (\cref{tab:arms}), which the proxy reproduces in sign on all four metrics. Mixed batches lose authorship and conflict AUC, and content masking (PCM) in place of the expert loses on all four metrics. SupCon diverged and is omitted (\cref{tab:ablations}).}
  \label{fig:proxy}
\end{figure*}

\textbf{The proxy reproduces the sign of the full-size expert gap, not its size.} Removing the expert at proxy scale raises pair AUC and $k$-means V and lowers conflict AUC and $W$, all outside the seed range (\cref{fig:proxy}). The full-size gap has the same sign on all four metrics; it is larger on pair AUC, V and $W$ and smaller on conflict AUC. We therefore read the proxy for direction only. Two cautions apply to every row: a three-seed range is a lenient noise floor, and all arms are compared at a fixed step rather than at each arm's style peak, so a difference in $W$ can partly reflect a peak that comes either earlier or later.

\begin{table*}[t]
  \centering
  \small
  \setlength{\tabcolsep}{3.5pt}
  \caption{\textbf{Ablations at proxy scale} ($B{=}128$, 1k steps, held-out authors). $\Delta$ against the
  control; \pmstd{s} is its standard deviation over 3 seeds. \textit{Grey}: within the range of the control seeds.}
  \label{tab:ablations}
  \begin{tabular}{@{}l cccccc@{}}
    \toprule
    Variant & Pair AUC & V & MRR & Conflict & Lift$\downarrow$ & $W$ \\
    \midrule
    Control (gated \poe{})                 & .941\pmstd{.001} & .659\pmstd{.010} & .985\pmstd{.001} & .848\pmstd{.002} & .579\pmstd{.001} & .070\pmstd{.015} \\
    \midrule
    no content expert                      & +.009 & +.041 & +.003 & $-$.060 & +.085 & $-$.049 \\
    no content expert, + PCM               & $-$.016 & $-$.025 & $-$.005 & $-$.095 & +.077 & $-$.054 \\
    expert: Qwen3-8B $\to$ MiniLM          & +.003 & +.013 & +.002 & $-$.006 & +.009 & \textcolor{gray}{$-$.008} \\
    ModernBERT $\to$ RoBERTa-large         & $-$.012 & +.015 & $-$.015 & $-$.026 & $-$.004 & +.026 \\
    ModernBERT $\to$ DeBERTa-v3-large      & $-$.015 & $-$.011 & $-$.019 & +.004 & $-$.028 & +.084 \\
    domain-homogeneous $\to$ mixed batches & $-$.041 & $-$.024 & $-$.031 & $-$.068 & +.010 & +.289 \\
    sigmoid $\to$ softmax SupCon$^\ddagger$ & $-$.260 & $-$.188 & $-$.554 & $-$.188 & $-$.035 & +.526 \\
    \midrule
    \textit{full size, no expert}          & \textit{+.018} & \textit{+.075} & \textit{+.005} & \textit{$-$.044} & \textit{+.096} & \textit{$-$.075} \\
    \bottomrule
  \end{tabular}
  \\[2pt]
  {\footnotesize $^\ddagger$Diverged (training loss rose after step $\sim$300); its $W$ is measured on a broken embedding.}
\end{table*}

\textbf{A small expert does nearly as well.} Replacing the 8B content expert by a small sentence encoder changes every held-out metric by a small fraction of what removing the expert does, and leaves $W$ inside the seed range. We read this as: at this scale, what matters is having a content explanation to subtract, more than its quality.

\textbf{ModernBERT is the best backbone for authorship, not for style.} RoBERTa-large and DeBERTa-v3-large lower pair AUC and profile MRR but raise $W$. DeBERTa-v3-large also lowers content pull and keeps conflict AUC, so at proxy scale it relies less on content than ModernBERT. We keep ModernBERT for its authorship scores and its longer inference context.

\textbf{Mixed batches cost authorship but raise $W$.} Batches that mix all corpora lower every held-out authorship metric, more than any other arm that trains stably, and raise $W$ to several times the untrained backbone. This argues against our batching choice on the style side, and it also shows that $W$ is not a target on its own: the arm that maximises it is the worst authorship model. We hypothesise, without testing it, that mixed batches reward cross-corpus format cues (\cref{sec:method:batch}); in addition, the expert's standardisation of content cosines (\cref{sec:method:poe}) is dominated by cross-corpus pairs in mixed batches, so the expert partly explains the corpus away. Softmax SupCon diverged and is not plotted (\cref{tab:ablations}), which is consistent with the sigmoid loss being the more stable choice at small batch sizes.

\textbf{Masking content does not replace the expert.} Adding PCM to the no-expert arm lowers every held-out authorship metric and also conflict AUC, so hiding content does not help the model win content conflicts. Content pull barely moves and $W$ is unchanged within the seed spread. Masking removes author signal together with topic, whereas the expert removes only what content already explains. This is a single seed, and the seed spread is measured on the control, not on the no-expert arm.

\subsection{Amplifying Style is possible, but limited}
\label{sec:results:where}

The surface style that authorship training attenuates is still linearly present in the embedding. Amplifying a fixed set of edit-displacement directions at export (EL-0, \cref{sec:validation:lens}), with no training, raises \steb{} content independence, order alignment and Dialect in all three arms by similar amounts (\cref{tab:el0}). The Definitional score rises less than content independence alone, because Genre and Linguistic Features fall in every arm. The lens moves the embedding along the same trade-off rather than escaping it.

\begin{table}[t]
  \centering
  \small
  \setlength{\tabcolsep}{3.6pt}
  \caption{\textbf{A fixed lens uplifts style.} \steb{} scores without and with EL-0 (amplifying 16 edit directions by 1.5 at export, no training).}
  \label{tab:el0}
  \begin{tabular}{@{}ll ccccc c@{}}
    \toprule
    Arm & Lens & Op. & Def. & Order al. & Dialect & CI & Clust.$^\S$ \\
    \midrule
    Bare           & --   & 51.19 & 45.62 & 22.28 & 56.63 & 10.88 & 22.76 \\
                   & EL-0 & 51.73 & 46.44 & 23.91 & 58.39 & 13.83 & 23.90 \\
    \poe{}         & --   & 52.15 & 48.90 & 27.41 & 66.20 & 19.46 & 22.44 \\
                   & EL-0 & 51.52 & 49.48 & 29.16 & 67.35 & 22.34 & 18.30 \\
    \modelname{}   & --   & 52.45 & 48.76 & 27.28 & 64.53 & 18.56 & 24.36 \\
                   & EL-0 & 51.70 & 49.47 & 29.30 & 66.24 & 21.61 & 19.45 \\
    \bottomrule
  \end{tabular}
\end{table}

\textbf{The gain is not on the sets closest to the edits.}  The content-independence gain comes mostly from sets of diverse styles, dialect and register (the Corpus of Diverse Styles, AAVE--SAE, STEL register, parallel Shakespeare). SynthSTEL feature, whose capitalisation and punctuation contrasts overlap the lens edits, gains less, and StylePTB and STEL feature do not change. The ordering is the same in all three arms. The directions come from casing, punctuation, vowel elongation and discourse markers, yet they carry register and dialect contrasts that none of the edits produces directly.

\textbf{The lens costs the expert arms clustering, mostly on a few volatile items.} With EL-0, Operational falls for both expert arms, mostly through clustering. Per item the clustering change is small and concentrated on \texttt{telegram-spam-ham} and two DetectRL attack sets, the bimodal sets of \cref{sec:results:bench}. In the bare arm the lens raises every Operational family except all-to-all pair classification and probing, and the Operational score with it.

\textbf{The lens does not replace the expert either.} The bare arm, whose $W$ never reaches the untrained backbone (\cref{fig:tradeoff}), gains as much content independence under the lens as the expert arms, yet it stays far below \poe{} without the lens. The expert changes what the encoder learns; the lens only reweighs what it already encodes. Because the lens is applied at each arm's style peak, these results show that style is attenuated at the peak. They do not show that the style lost after the peak (\cref{fig:longrun}) can be recovered.

\section{Discussion}
\label{sec:discussion}

\textbf{Q1: Does contrastive authorship training trade style for authorship? \textit{Yes, in every arm we trained.}}
Past each run's style peak, every held-out authorship metric keeps improving while $W$ falls (\cref{fig:tradeoff}, \cref{tab:converge}). The trade-off takes two forms, depending on whether content is handled.

\textbf{The context expert turns contrastive authorship training into a pretraining phase for style detection}. Once the model discards the need to handle content -- the expert's role --, early training begins by picking up common style cues ($W$ .011 at s100 to 2.4--2.7$\times$ the untrained backbone at the peak). As training moves forward, authorship hard negatives appear, driving the learning of the authorship objective at the expense of generalized stylistic features (\cref{fig:tradeoff}).

On the other hand the bare model barely improves $W$, meaning no new style cues appear beyond what the warm-start model contains, being gradually discarded before even reaching the backbone-level $W$. When content is partially removed, the model naturally picks up style, otherwise other features (like topic preference) are prioritized and exploited.


\textbf{Why style erodes.}
We find compelling evidence that, when content-controlled, the authorship objective itself erodes style. \textit{(Analytically)} the target conflict itself (\cref{lem:conflict}: style twins are hard negatives for authorship and positives for style) \textit{(Empirically 1)} past the peak the gains are largest on conflict AUC (.016--.018 vs .003--.004 pair AUC), i.e.\ the objective is still mining hard pairs while $W$ falls. \textit{(Empirically 2)} erosion appears in all three arms, so the expert does not cause it. \textit{(Past research)} it matches the learn-then-unlearn pattern of \citet{xue2023features}.

\textbf{Q2: Does stopping at the style peak give a better style embedding than training on? \textit{Yes on every style measure we have, at no cost to the Operational score but at a cost to \steb{}'s authorship tasks.}}
Against the stop checkpoint and the continuation to s2400, the peak has the higher $W$ and the higher \steb{} Definitional, order-alignment and content-independence scores (\cref{tab:converge}, \cref{fig:longrun}). Training on does not return the lost style: over the continuation $W$ stays flat. What training on achieves is better pre-defined pair classification and retrieval, cancelling out in the Operational average. Stopping at the peak is model selection over a pareto front, not a free gain.

\textit{Implication for model selection.} Held-out authorship metrics are still rising at each run's stop, therefore a criterion that selects on authorship would always pick a post-peak checkpoint. It costs \steb{} Definitional score, order alignment and content independence. While we do not claim that selecting on authorship is worse overall, there are indications that style loss can hurt out-of-domain authorship, an overfitting of sorts.

\textbf{Q3: What do the content expert, its gate and the batching contribute? \textit{The expert carries the result; the gate adds interpretability, not accuracy; domain-homogeneous batches increase authorship.}}
The content expert moves the model out of the authorship--content trade-off: raises conflict AUC, $W$ and \steb{} content independence together, with loss of held-out pair AUC (\cref{tab:arms}, \cref{tab:conflict}, \cref{tab:content-robust}). At proxy scale, a small sentence encoder serves nearly as well as an 8B one, so we think the expert's value lies in providing a content explanation to subtract more than in the quality of that explanation. The gate is interchangeable with the plain expert on every metric; we keep it because its corpus weights follow how much each corpus' authorship is explained by content (\cref{app:gate}). Domain-homogeneous batches give the best held-out authorship. Mixed batches raise $W$ far more, which we do not read as better style: with few same-corpus negatives, the model may learn corpus-level format contrasts that several rewrite families also change (\cref{sec:method:batch}); this is untested.

\textbf{Removing all content is the wrong target for authorship.}
Our objective is authorship, not style. While we find stylometry compellingly useful for authorship representation, the focus on authorship stands firmly. In this context, we choose to allow leakage into the model in a controlled way via the Product of Experts. The content-only expert separates held-out authors at pair AUC .791, above every style model (.704--.734) and both LUAR models, yet fails conflicts (.278) (\cref{tab:conflict}); On the other hand the style models are \textit{nearly} content-blind (lift .526--.549) but weaker at authorship; masking content (PCM) lowers every held-out authorship metric and conflict AUC (\cref{tab:ablations}); the expert keeps pair AUC at .943 while cutting 59--63\,\% of the bare arm's content pull above chance. Overall, for STEB authorship non-overlapping tasks, the proposed model still dominates; as training stops early at 800 steps exact-text contamination is unlikely and overlap is spread across many domains, therefore generalization still shows across out-of-domain sets.

\textbf{Q4: Is the eroded style lost, or can it still be recovered from the embedding? \textit{At the peak it is attenuated, not lost; whether style lost after the peak can be recovered remains open.}}
A fixed lens that amplifies a few edit directions at export, with no training, raises content independence, order alignment and Dialect in every arm, including the bare arm, whose $W$ never reaches the backbone (\cref{tab:el0}). The gains land on register and dialect sets rather than on those closest to the edits. Amplified directions carry more than the surface edits that define them. The lens are a trade: Genre and Linguistic Features fall in every arm, and the expert arms lose clustering on a few volatile items. Nor does it replace the expert: the bare arm with the lens stays far below the expert arms without it. While the expert changes what the encoder learns; the lens only reweighs what the encoder already knows. 

\textbf{Implications for benchmarks and model selection.}
\begin{enumerate}
    \item \textit{Selection}: every held-out authorship metric is still rising at each run's stop, so selecting on authorship picks a post-peak checkpoint; on \steb{} costs Definitional, order alignment and content independence, not Operational (52.45 / 52.41 / 52.34 at s800 / s1200 / s2400). A style metric is needed only if the release should keep its style scores; say that, not that authorship selection is worse overall.
    \item \textit{\steb{} content independence}: across models it tracks low content pull (Spearman with lift $-$.79, $p{=}.01$, $n{=}10$ models of \cref{tab:conflict}), but within our run lift falls while CI falls (\cref{fig:longrun}), so CI measures style sensitivity at fixed content more than content blindness.
\end{enumerate} 

\subsection{Limitations}
First and foremost, while we are the first to present the Style-Authorship trade-off, we have not been able to propose a more sophisticated alternative to early stopping (and accepting the trade-off whole). Instead it is hypothetically possible to find a ranking according to our \cref{lem:coexist}, where we find that while coexistence of objectives is technically possible, the authorship objective can't achieve it.

Our early stopping is flawed too, as we only use a single dataset the style sensitivity is equally limited to the dataset style. While using LLMs breaks this constraint somewhat, we are still bound by the huge data overlap with validation sets. Our prioritization of heterogeneity in data has left us with little space to validate.

We have found that the amplification lens (i.e. EL-0) is able to surface style features, however these experiments raise another question: if style is still present in the model, how can we effectively bring it out? We have found no compelling answer to this issue.

\section{Conclusions and Future Directions}
\label{sec:conclusions}
We present the Style-Authorship Trade-off of contrastive authorship objectives. Analytical, empirical as well as previous results support the Trade-off existence and our approach to overcome it. We come to a strong conclusion: the authorship objective is able to hurt its own generalization abilities, costing style sensitivity at every step past the peak.

Overcoming the style challenges, we integrate a novel architecture for authorship representation that settles a new state of the art while keeping style characteristics amplifiable within the end representation.

Thus, an open research question appears: \textbf{is there a style-authorship compatible objective?} We find that any model using authors as labels for their approach (either contrastive or negative-free) is subject to the style-authorship trade-off. Thus, if any possible objective exists is a hypothetical. Our efforts have failed to find this objective, but it is not theoretically impossible.  

On the operational side of things, our \modelname{} model does not lead on every single category. While it may be achievable to top the model using exclusively contrastive objectives and control mechanisms, it is obviously out of reach for our budget and compute.

\section*{Generative AI usage statement}
The authors acknowledge that generative AI has been used to write text and code. Otherwise, everything else is human-made, including:  Conceptualization, Model design and Validation methodology. Furthermore, every line of this manuscript has been reviewed, validated and accepted by a human. The authors take full responsibility for all assertions being made in this paper.

\section*{Acknowledgments}
This work was supported by the following projects and funding bodies: the H2020 TMA-MSCA-DN TUAI project “Towards an Understanding of Artificial Intelligence via a Transparent, Open and Explainable Perspective ” (HORIZON-MSCA-2023-DN-01-01, Grant Agreement No. 101168344); by the "SmartVote" project, funded by Google.com ( Grant Number: 2024-352130). Furthermore, this work was supported by the project "Sistema de Análisis Multimodal de Integridad y Autenticidad Audiovisual (MIRA-AV)" (CPP2025-012771), funded by MICIU/AEI/10.13039/501100011033, by DetoxLM granted by the Ministry of Science, Innovation and Universities (Plan Estatal de Investigación Científica, Técnica y de Innovación 2024-2027 PID2025-172733OB-I00); and the Comunidad Autónoma de Madrid through the CIRMA-CAM project (TEC-2024/COM-404). This research was sponsored by the NATO Science for Peace and Security Programme under grant id. G7711.

\bibliographystyle{plainnat}
\bibliography{references}

\clearpage
\appendix

\section{Proofs}
\label{app:proofs}

\begin{proof}[Proof of Lemma~\ref{lem:coexist}]
Fix an anchor $i$ and let $A_i$, $S_i$ be the sets of other documents that share its author and its style. The
authorship constraints at $i$ are the comparisons $(j,k)\in A_i\times\overline{A_i}$; the style constraints are
the comparisons $(j,k)\in S_i\times\overline{S_i}$, each with $\phi(i,j)>\phi(i,k)$ required.

\emph{(a)} A comparison is required by both targets with opposite signs exactly when $j\in A_i\cap\overline{S_i}$
(\textsc{ax}) and $k\in\overline{A_i}\cap S_i$ (\textsc{tw}): authorship requires $\phi(i,j)>\phi(i,k)$ and style
requires $\phi(i,k)>\phi(i,j)$. A real-valued $\phi$ satisfies at most one of these two strict inequalities.
There are $X_iT_i$ such comparisons at anchor $i$, and comparisons at different anchors are distinct
constraints, so any $\phi$ violates at least $\sum_i X_iT_i$ constraints.

\emph{(b)} The type of a pair is symmetric, since sharing an author and sharing a style are both symmetric
relations, so $\ell(i,j)=\ell(j,i)$ is well defined. Let $L$ be the symmetric matrix with $L_{ij}=\ell(i,j)$ for
$i\neq j$ and $L_{ii}=0$, and let $G=I+\varepsilon L$ with $0<\varepsilon<1/(3(n-1))$. Every row satisfies
$\sum_{j\neq i}|G_{ij}|\le 3\varepsilon(n-1)<1=G_{ii}$. By the Gershgorin circle theorem every eigenvalue of $G$
is positive, so $G$ is positive definite and has a Cholesky factorisation $G=Z^\top Z$, $Z\in\mathbb{R}^{n\times
n}$. The columns $\emb{i}$ of $Z$ have $\|\emb{i}\|^2=G_{ii}=1$ and $\cosim(\emb{i},\emb{j})=\varepsilon\,
\ell(i,j)$, so the cosine orders pairs exactly as their levels do.
\begin{itemize}
  \item Authorship: same-author levels $\{3,2\}$ exceed different-author levels $\{1,0\}$, so every authorship
        constraint holds.
  \item Style: same-style levels are $\{3,1\}$ and cross-style levels $\{2,0\}$. The comparisons $3>2$, $3>0$ and
        $1>0$ hold; $1>2$ fails. The failing comparisons are exactly \textsc{tw} over \textsc{ax}, of which there
        are $X_iT_i$ at anchor $i$.
\end{itemize}
The violations therefore number exactly $\sum_iX_iT_i$, which matches (a). For the style-first order, use the
levels $3,1,2,0$ for \textsc{as}, \textsc{ax}, \textsc{tw}, \textsc{st}. Then every style constraint holds and
only the authorship comparisons of \textsc{ax} over \textsc{tw} fail.

\emph{(c)} By (a), both targets hold only if $\sum_iX_iT_i=0$, that is, $X_iT_i=0$ for every $i$. Conversely, if
it is $0$, the construction in (b) violates nothing. If every author writes in one style, there are no
\textsc{ax} documents ($X_i=0$); if no two authors share a style, there are no twins ($T_i=0$).
\end{proof}

\section{Training Data}
\label{app:data}
This appendix gives, for each of the 14 training corpora of \cref{tab:datasets}, the preprocessing applied before
training and its statistics. All steps are in the corpus loaders of \texttt{data.py}; the per-corpus metadata
(lengths, language, duplicate flags, author keys) is built by \texttt{data\_gathering.ipynb}.

\textbf{Shared steps.} A document is kept if it has an author key and more than 120 characters (500 for Caselaw),
measured after cleaning. Authors need more than 16 kept documents. In each corpus, the 200 eligible authors with
the smallest hash of their key are held out for validation, independently of the seed. Training never sees them.
At sampling time, a leading or trailing run of up to three sentences or lines that an author repeats verbatim
across the sampled documents (signatures, taglines, templated intros) is removed if it spans at least 30
characters; shorter recurring phrases (``Thanks!'') are kept as habits. Documents are read from their beginning
and truncated to 512 tokens.

\textbf{Statistics.} Authors and documents count the training authors (held-out authors excluded) and all their
kept documents; every visit to an author samples 8 of them. Lengths are measured on what the model reads: 8
sampled documents of each of 500 random training authors (4{,}000 documents per corpus, seed 43), after all
cleaning, in whitespace words and ModernBERT tokens; ``$>$512'' is the share truncated. In total:
474{,}477 training authors and 55.6\,M documents.

\subsection{Million Authors Corpus (Wikipedia)}
Article-namespace edits only, keyed by contributor ID; anonymous edits are dropped. Wiki markup is removed (footnotes, templates, tables, category and media lines, list and heading markers, bold/italics, HTML tags), keeping link labels and heading text. Edits that are only markup fall below the length bar.
\textit{Statistics:} 40{,}454 authors (+200 held out); 4.60\,M documents; 113.7 per author (median 39); median length 185 words, 285 tokens; 15.5\,\% over 512 tokens.

\subsection{Goodreads Reviews}
English reviews only, keyed by reviewer. Length is measured without URLs, which drops rating-only (``3.5 stars'') and link-only reviews; repeats of a reviewer's own text are removed.
\textit{Statistics:} 99{,}217 authors (+200 held out); 9.74\,M documents; 98.1 per author (median 44); median length 76 words, 95 tokens; 7.2\,\% over 512 tokens.

\subsection{Steam Reviews}
Only reviews with a SteamID64; reviews under a display name alone are dropped, because a display name is shared by many people. Repeats of a reviewer's own text (copypasta posted on many games) are removed.
\textit{Statistics:} 4{,}178 authors (+200 held out); 130{,}673 documents; 31.3 per author (median 23); median length 86 words, 110 tokens; 7.2\,\% over 512 tokens.

\subsection{Twitter}
English tweets, keyed by user. Mentions and URLs are replaced by \texttt{<MENTION>} and \texttt{<URL>}, and length is measured without them. Repeats of a user's own tweets (feeds, bots) are removed.
\textit{Statistics:} 70{,}724 authors (+200 held out); 17.20\,M documents; 243.3 per author (median 166); median length 31 words, 52 tokens; 0.0\,\% over 512 tokens.

\subsection{Reddit TL;DR (Webis-TLDR-17)}
The raw body, which keeps the author's line breaks (the normalised fields collapse them). Deleted accounts, AutoModerator and two repost bots that carry other people's texts are excluded.
\textit{Statistics:} 16{,}801 authors (+200 held out); 514{,}229 documents; 30.6 per author (median 23); median length 190 words, 249 tokens; 19.2\,\% over 512 tokens.

\subsection{Blog Authorship Corpus}
Encoding errors are fixed, HTML entities decoded, the corpus' \texttt{urlLink} placeholder removed and line breaks (flattened into runs of spaces) restored. Non-English posts, repeats of a blogger's own text and texts posted under several bloggers (17\,\% of posts, mostly empty or test posts) are removed.
\textit{Statistics:} 5{,}398 authors (+200 held out); 379{,}323 documents; 70.3 per author (median 35); median length 171 words, 228 tokens; 19.6\,\% over 512 tokens.

\subsection{FanFiction.net}
English stories only, keyed by author name. The metadata header (category, rating, summary, \dots) is cut and the author's name is masked as \texttt{<AUTHOR>}. Only the first 32k characters of each story are read.
\textit{Statistics:} 59{,}571 authors (+200 held out); 2.10\,M documents; 35.2 per author (median 25); median length 2120 words, 2994 tokens; 93.8\,\% over 512 tokens.

\subsection{Project Gutenberg (chapters)}
Books split into chapters, one document per chapter; tables of contents, indexes and other listings are dropped. Translations are keyed by their translator (from the Project Gutenberg catalogue), not the original author. Back matter after the last ``THE END'' is cut, and edition artefacts that identify a book rather than its writer are removed or normalised: page markers, footnote anchors, illustration tags, HTML and underscore italics, zero-width characters, curly quotes and dash variants. Each visit samples one chapter per book in turn, so positives span as many books as possible.
\textit{Statistics:} 5{,}768 authors (+200 held out); 470{,}372 documents; 81.5 per author (median 34); median length 2579 words, 3352 tokens; 96.4\,\% over 512 tokens.

\subsection{RealNews}
Keyed by the article's ``By \dots'' byline, else by a person-like entry of its author field. Opening byline lines are stripped and the author's name is masked as \texttt{<AUTHOR>} (bio lines, sign-offs).
\textit{Statistics:} 58{,}748 authors (+200 held out); 11.17\,M documents; 190.2 per author (median 57); median length 519 words, 693 tokens; 67.9\,\% over 512 tokens.

\subsection{Caselaw Access Project}
Signed opinions, keyed by court and judge surname. Opinions of 500 characters or fewer (one-line dispositions) are dropped, and up to four short leading lines that name the judge or read as a header (``Opinion of the court delivered by'') are stripped.
\textit{Statistics:} 20{,}197 authors (+200 held out); 4.43\,M documents; 219.5 per author (median 85); median length 1829 words, 2364 tokens; 92.1\,\% over 512 tokens.

\subsection{arXiv}
Abstracts only, keyed by submitter, a proxy for the writer. Collective submitters (collaborations, proceedings, journals, committees, offices) are excluded.
\textit{Statistics:} 9{,}819 authors (+200 held out); 534{,}763 documents; 54.5 per author (median 45); median length 124 words, 183 tokens; 0.2\,\% over 512 tokens.

\subsection{Stack Exchange}
Questions, keyed by site and user ID, since IDs are only unique within a site. The deleted/community user is excluded. HTML tags are removed, keeping the text between them (including code blocks).
\textit{Statistics:} 81{,}164 authors (+200 held out); 3.22\,M documents; 39.7 per author (median 27); median length 110 words, 204 tokens; 15.7\,\% over 512 tokens.

\subsection{Bluemoon Roleplay}
Keyed by forum username. The scrape lost every line break, gluing sentences together; a line break is restored wherever a sentence end touches the next capitalised word.
\textit{Statistics:} 677 authors (+200 held out); 227{,}594 documents; 336.2 per author (median 59); median length 178 words, 222 tokens; 17.0\,\% over 512 tokens.

\subsection{YouTube Transcripts (Common Pile)}
Keyed by channel. Length counts Latin-script characters only, which drops empty and other-script transcripts. Speech-recognition noise is removed (non-Latin runs, repeated characters or words), and channel greetings and sign-offs (``welcome back to'', ``subscribe'') in the first and last three sentences are dropped.
\textit{Statistics:} 1{,}761 authors (+200 held out); 884{,}909 documents; 502.5 per author (median 168); median length 1454 words, 1708 tokens; 78.0\,\% over 512 tokens.

\section{Train-validation overlap}
\label{app:contamination}
We track register overlap, not an exact text-match contamination. We report on \cref{tab:contamination} our overlapping registries and dataset, which are taken into account for expressing results fairly.
\begin{table}[t]
  \centering
  \small
  \caption{\textbf{Platform overlap between training data and \steb{} datasets}, per model. Tier 1 = same
  platform as a training corpus; tier 2 = same platform, different sub-source (sensitivity only).
  $^{*}$Text-level check: all 2{,}000 sampled \texttt{probing\_blog} texts and all 100 \texttt{probing\_blog\_small}
  texts appear verbatim in our Blog source corpus.}
  \label{tab:contamination}
  \begin{tabularx}{\linewidth}{@{}l X l@{}}
    \toprule
    Training platform & \steb{} datasets & Overlapping models \\
    \midrule
    Fanfiction       & pan18 cross-domain AA, pan20/21 AV, fanfiction, pan26 style change (3) & ours \\
    Stack Exchange   & stackexchange retrieval, probing, politeness; pan18/22 style change (4) & ours \\
    arXiv            & MTD DetectRL-arXiv, M4-arXiv & ours \\
    Twitter          & twitter\_aave\_sae & ours, \starone{} \\
    Reddit TL;DR     & MTD MAGE-tldr & ours, \starone{} \\
    Wikipedia        & MTD M4-wikipedia & ours \\
    Blog             & blog\_gender, blog\_age; probing\_blog(\_small)$^{*}$ & ours, \starone{} \\
    \midrule
    \multicolumn{3}{@{}l}{\textit{Tier 2}} \\
    Reddit (other)   & pan23--25 style change (9), probing\_reddit, MTD M4-reddit, MAGE-cmv, MAGE-eli5 & ours, \starone{}, LUAR, LUSR \\
    Wikipedia talk   & wikipedia\_politeness & ours \\
    \bottomrule
  \end{tabularx}
\end{table}

\section{Metrics}
\label{app:metrics}
\Cref{tab:metrics} defines every metric we report from our own validation, with added comments on their compute.

\begin{table*}[t]
  \centering
  \small
  \caption{\textbf{Validation metrics.} Plain cosine similarity of
  the style embedding.}
  \label{tab:metrics}
  \begin{tabularx}{\textwidth}{@{}l l X@{}}
    \toprule
    Metric & Set & Definition  \\
    \midrule
    Pair AUC        & held-out authors & ROC AUC over all document pairs of a corpus, same author = positive; macro over corpora pair cls. \\
    k-means V       & held-out authors & V-measure of k-means ($k$ = authors in the corpus) against author labels; macro over corpora \\
    Profile MRR     & held-out authors & each author's documents split into two halves, each averaged into a profile; every profile ranks all profiles of the other half; MRR of the true author, both directions; macro over corpora \\
    Conflict AUC    & conflict set & AUC of same-author/different-item pairs against different-author/same-item pairs; 0.5 = content decides as often as authorship\\
    \rowcolor{gray!12}
    Style win rate $W$ & held-out style set & share of comparisons where a rewrite is closer to another passage in its style than to its own passage in another style (\cref{eq:winrate}); paired SE over $M'{=}531$ passages \\
    \bottomrule
  \end{tabularx}
\end{table*}

\section{Hyperparameters and Compute}
\label{app:hparams}

\Cref{tab:hparams} gives the full training configuration of \modelname{} and of the proxy runs used for the
ablations. The proxy keeps the recipe and shrinks the batch eightfold, scaling the learning rate by
$1/\sqrt{8}$.

\begin{table*}[t]
  \centering
  \small
  \caption{\textbf{Training configuration.} ``---'' = same as full size.}
  \label{tab:hparams}
  \begin{tabularx}{\textwidth}{@{}l X X X@{}}
    \toprule
    Group & Setting & Full size & Proxy \\
    \midrule
    \multirow{4}{*}{Encoder}
      & backbone                          & ModernBERT-large & --- (or RoBERTa-/DeBERTa-v3-large) \\
      & pooling; embedding size           & mean; 1{,}024 & --- \\
      & max.\ tokens per document         & 512 & --- \\
      & precision                         & bf16 mixed & --- \\
    \midrule
    \multirow{5}{*}{Batches}
      & documents per batch               & 1{,}024 (128 authors $\times$ 8) & 128 (16 $\times$ 8) \\
      & microbatch                        & 16 documents (packed) & --- \\
      & composition                       & one corpus per batch, seeded order, equal share per corpus & --- (or uniform mix) \\
      & document sampling                 & cycle through each author's documents without repeats & --- \\
      & min.\ documents per author        & $>16$ & --- \\
    \midrule
    \multirow{6}{*}{Optimiser}
      & optimiser                         & AdamW, $\beta = (0.9, 0.95)$, weight decay 0 & --- \\
      & learning rate (encoder)           & $3.54\times10^{-5}$ & $1.25\times10^{-5}$ \\
      & learning rate (loss scale, bias, gate) & $5\times10^{-3}$ & --- \\
      & warm-up (linear)                  & 500 steps & 50 steps \\
      & schedule after warm-up            & constant; no decay & --- \\
      & gradient clipping                 & 1.0 & --- \\
    \midrule
    \multirow{3}{*}{Loss}
      & initial scale $e^{t}$; bias $b$   & 10; $-10$ (positives and negatives unweighted) & --- \\
      & EMA of weights $\beta$            & 0.99, every step & --- \\
    \midrule
    \multirow{5}{*}{Expert}
      & model; instruction; tokens        & Qwen3-Embedding-8B; see \cref{sec:method:poe}; 256 & --- (or all-MiniLM-L6-v2) \\
      & weight $\alpha'$ (cosine units)   & 0.1 & --- \\
      & batches before the expert starts  & 16 & --- \\
      & gate (\cref{eq:gate}) inputs      & expert embedding, corpus, log length & --- \\
      & gate EMA; clip; init              & 0.99; $[\nicefrac14, 4]$; zero & --- \\
    \midrule
    \multirow{4}{*}{Stopping}
      & validation interval               & 100 steps & --- \\
      & monitor; armed from               & $W$; step 500 & $W$ (logged only) \\
      & patience; threshold               & 3 validations; 2 paired SE & never stops \\
      & budget                            & until the stop (cap $10^5$) & 1{,}000 steps \\
    \midrule
      & seed                              & 43 & 43 (control also 44, 45) \\
    \bottomrule
  \end{tabularx}
\end{table*}

\textbf{Compute.} All training and evaluation ran on a single NVIDIA GB10 (Grace--Blackwell, 128\,GB unified memory). \Cref{tab:compute} gives the wall-clock cost. The content expert runs on the same GPU through a vLLM server (30\,\% of its memory) and is the main cost difference between the PoE arms and the bare arm.

\begin{table}[t]
  \centering
  \small
  \caption{\textbf{Compute per run} on one GB10. Time per step is training only.}
  \label{tab:compute}
  \begin{tabular}{@{}l r r r@{}}
    \toprule
    Run & Steps & s/step & Wall-clock (h) \\
    \midrule
    \textbf{\modelname{}} (gated PoE) & 1{,}200 & 45.8 & 25.8 \\
    PoE                               & 1{,}500 & 49.8 & 41.2 \\
    Bare                              & 1{,}500 & 18.7& 20.8 \\
    Proxy arm (gated PoE, $B{=}128$)  & 1{,}000 & 12.3 & 6.7 \\
    \bottomrule
  \end{tabular}

\end{table}

\section{The Gate as a Map of the Training Set}
\label{app:gate}
The gate is not kept for its scores, although it headlines \steb{} strongly. Against the plain product of experts it changes \steb{} by $+0.30$ Operational and $-0.14$ Definitional (\cref{tab:arms}). Instead, we keep it because it shows how much content explains authorship in each training corpus. 

Every batch comes from a single corpus  (\cref{sec:method:batch}), so the gate's mean weight over a corpus' batches (\cref{eq:gate}) measures how strongly training leans on the content expert there.

Across the 14 corpora, the gate weight follows the held-out pair AUC of the content expert alone (Spearman $\rho=.71$, $p=.005$; \cref{tab:gate}). Where topic identifies the author (arXiv, Twitter, YouTube, Gutenberg), the expert gets 7--13\,\% more weight than average. Where it does not (Blog, Caselaw, Reddit, Goodreads), it gets 6--14\,\% less. The ordering is stable over training (Spearman $.90$ between steps 800 and 1{,}200). The exceptions are Steam and RealNews. 

\begin{table}[h]
  \centering
  \small
  \caption{\textbf{The gate puts more content-expert weight where content predicts authorship.} Gate weight $r$ at the selected checkpoint (steps 700--900): corpus mean relative to the mean over corpora, and within-corpus standard deviation; held-out pair AUC of the content-only expert. Sorted by the content-only AUC.}
  \label{tab:gate}
  \begin{tabular}{@{}l ccc@{}}
    \toprule
    Corpus & Relative gate mean & Gate s.d. & Content-only AUC \\
    \midrule
    Steam reviews          & 1.02 & .143 & .655 \\
    Goodreads              & 0.90 & .159 & .678 \\
    Reddit TL;DR           & 0.94 & .156 & .695 \\
    Blog Authorship        & 0.87 & .146 & .697 \\
    Caselaw                & 0.86 & .116 & .708 \\
    Bluemoon               & 1.04 & .197 & .769 \\
    Stack Exchange         & 0.92 & .151 & .779 \\
    FanFiction.net         & 1.06 & .140 & .780 \\
    Twitter                & 1.12 & .166 & .864 \\
    Million Authors (Wiki) & 1.04 & .123 & .867 \\
    RealNews               & 0.96 & .120 & .871 \\
    YouTube                & 1.07 & .161 & .889 \\
    Gutenberg (chapters)   & 1.07 & .131 & .906 \\
    arXiv                  & 1.13 & .163 & .911 \\
    \bottomrule
  \end{tabular}
\end{table}

\section{The Held-out Style Set}
\label{app:styleset}
Code: \texttt{directions/stylegen2/} (\texttt{sample.py}, \texttt{generate.py}, \texttt{build\_set.py}). The
families, the filters and the metric were fixed on a 20-source pilot, before any model was scored on the set.

\textbf{Source texts.} State of the Union and inaugural addresses from 1945 onwards (American Presidency Project,
via the \texttt{chrissoria/presidential-speeches} dataset). We chose them because they overlap neither our training
corpora nor any \steb{} dataset, so stopping on this set never selects on test data. Earlier addresses are excluded
because their archaic English is close to \steb{}'s Shakespeare and Bible sets. Bracketed stage directions
(``[Applause]'') are removed. A passage is a run of consecutive paragraphs of one speech with 150--300 words; at
most six passages are taken per speech, spread evenly through it (seed 43). Of the 600 passages sampled, 66 shared
an identifier with another passage by the same president in the same year and were dropped (no kept rewrite
belongs to a dropped passage; all pass the content check below against their own source). The set keeps
\textbf{534 passages} from 93 addresses (99 passages from inaugurals) by 18 presidents, 1945--2025, with a median
of 271 words.

\textbf{Generation.} Qwen3.8-27B (FP8, vLLM, thinking off), temperature 0.7, top-$p$ 0.8, top-$k$ 20, at most
$\lfloor 1.8\times1.4\times\text{(source words)}\rfloor+64$ output tokens. Every request uses the system prompt below and one
instruction from \cref{tab:stylegen-prompts}, followed by ``Text to edit:'' and the passage. One rewrite per
(passage, family, level): 7{,}800 requests, 8 of which hit the token limit.

\begin{quote}\footnotesize
You edit texts along ONE stylistic dimension. Rules:
1.~Keep ALL of the content: every fact, claim, opinion, name and number. Do not add information, do not drop any,
do not summarise.
2.~Change ONLY the dimension you are asked to change. Everywhere else keep the original wording, vocabulary,
register, tone, person and punctuation habits as close as possible.
3.~Keep the same speaker and perspective.
4.~Output ONLY the edited text: no title, no preamble, no quotes around it, no notes.
\end{quote}

\begin{table}[t]
  \centering
  \footnotesize
  \caption{\textbf{Generation instructions} of the held-out style set, verbatim. Level 0 is the source.}
  \label{tab:stylegen-prompts}
  \begin{tabularx}{\linewidth}{@{}l r X@{}}
    \toprule
    Family & Level & Instruction \\
    \midrule
    Segmentation & $-2$ & Dimension: sentence length. Split the text into very short sentences of about 5 to 9 words each.$^a$ \\
                 & $-1$ & Dimension: sentence length. Split long sentences so that sentences are short, about 8 to 14 words.$^a$ \\
                 & $+1$ & Dimension: sentence length. Combine adjacent sentences into longer ones of about 30 to 45 words, using conjunctions and relative clauses.$^b$ \\
                 & $+2$ & Dimension: sentence length. Combine the text into very long sentences of 60 words or more (one or two per paragraph), using conjunctions and relative clauses.$^b$ \\
    \midrule
    Rhet.\ questions & 1 & Dimension: rhetorical questions. Turn exactly ONE statement into a rhetorical question that asserts the same thing. Leave every other sentence unchanged. \\
                 & 2 & \dots{} Turn about HALF of the statements into rhetorical questions that assert the same things. Leave the other sentences unchanged. \\
                 & 3 & \dots{} Turn nearly EVERY statement into a rhetorical question that asserts the same thing. \\
    \midrule
    Layout       & 1 & Dimension: layout. Break the text into many short paragraphs of one sentence each (a blank line between them). Do not change the sentences themselves. \\
                 & 2 & Dimension: layout. Turn the text into a list: a one-sentence lead-in line, then each point on its own line starting with `- '. Keep the original sentences as far as possible. \\
    \midrule
    Info.\ order & 1 & Dimension: information order. Reorder the text so the main point or conclusion comes FIRST and the supporting points, reasons and details follow. Reuse the original sentences; change only their order and the minimal linking words. \\
    \midrule
    Rhet.\ figures & $-1$ & Dimension: rhetorical figures. Remove rhetorical devices: repeated openings (anaphora), groups of three, parallel constructions and refrains. State each point once, plainly. Keep all content. \\
                 & $+1$ & Dimension: rhetorical figures. Add rhetorical devices: repeat an opening phrase across consecutive sentences (anaphora), group points in threes, use parallel constructions. Add no new content. \\
    \midrule
    British spelling & 1 & Dimension: spelling. Convert American spelling to British spelling (e.g.\ colour, organise, centre, defence, programme, labour, travelled). Change NOTHING else: not one other word or punctuation mark. \\
    \bottomrule
  \end{tabularx}
  \\[2pt]
  \parbox{\linewidth}{\scriptsize $^a$Followed by: ``Change only the sentence boundaries and the few connecting words
  this requires.'' $^b$Followed by: ``Change only sentence boundaries and connecting words.'' All four segmentation
  levels end with: ``Every sentence must be complete and grammatical (no fragments). Keep the original paragraph
  breaks; do not put sentences on separate lines.''}
\end{table}

\textbf{Filters.} A rewrite is kept if it finished without truncation, keeps at least 80\,\% of the source's content
words (words of four or more letters, stop-words excluded) and has 0.6--1.8 times its word count. The family checks
of \cref{tab:stylegen} then apply per passage; graded families (segmentation, rhetorical questions) and layout
drop all levels of a passage if any level fails, so every kept passage has the full ladder. Of the
$534\times13 = 6{,}942$ candidate rewrites, 4{,}950 (71\,\%) are kept (per-family counts in \cref{tab:stylegen}).

\textbf{Style win rate and its standard error.} $W$ (\cref{eq:winrate}) is computed on the L2-normalised
embeddings of the 534 sources and 4{,}950 rewrites. For each rewrite, the share of (positive, negative) pairs won
is averaged over the rewrite's levels within a family, then over the passage's families, then over passages. A
rewrite needs at least one positive and one negative, so passages with a single kept rewrite get no score; 531
passages ($M'$) have one. Two checkpoints are compared by the per-passage differences $\Delta_m$, with standard
error $\operatorname{sd}(\Delta)/\sqrt{M'}$. The stopping rule of \cref{sec:method:stop} ends a run when $W$ is
more than two such standard errors below its best for three validations in a row.

\section{Full \steb{} Results}
\label{app:steb}
\Cref{tab:steb-full} lists the score of every model of \cref{tab:steb} on each of the 120 \steb{} datasets 
Unlike the aggregate metrics redundancy clusters, dataset score does not depend on the pool of models it is scored with. 

{\scriptsize\setlength{\tabcolsep}{2.6pt}
\begin{longtable}{@{}lrrrrrrr>{\columncolor{gray!12}}r>{\columncolor{gray!12}}r>{\columncolor{gray!12}}r@{}}
\caption{\textbf{Full \steb{} results}, every dataset, scores $\times100$. Baselines as in \cref{tab:steb}; our three arms at their style peaks (shaded). Best of the row in \best{bold}, second \second{underlined}. $^\ddagger$Dataset from the same platform as one of our training corpora (tier~1 of \cref{tab:contamination}); \starone{} also trained on the platforms of the Blog, Twitter and Reddit TL;DR datasets. The family scores of \cref{tab:steb} average these rows over redundancy clusters, so for clustering, both pair classifications and order alignment they differ from the plain mean of the rows.}
\label{tab:steb-full} \\
\toprule
Dataset & MBERT & StyEmb & StyDist & LUAR-M & LUAR-C & \starone{} & LUSR & Bare & \poe{} & \modelname{} \\
\midrule
\endfirsthead
\toprule
Dataset & MBERT & StyEmb & StyDist & LUAR-M & LUAR-C & \starone{} & LUSR & Bare & \poe{} & \modelname{} \\
\midrule
\endhead
\bottomrule
\endfoot
\addlinespace
\multicolumn{11}{@{}l}{\textit{Clustering (V-measure), 52 datasets}} \\
bible\_versions & 4.9 & 9.2 & \second{12.8} & 6.7 & 4.6 & 9.9 & \best{16.8} & 6.0 & 12.4 & 12.6 \\
blog\_age$^\ddagger$ & 5.3 & 13.9 & 13.6 & 3.9 & 17.7 & \best{41.0} & 7.1 & 16.0 & \second{20.2} & 18.4 \\
blog\_gender$^\ddagger$ & 1.0 & 2.9 & 1.1 & \second{20.7} & 7.5 & \best{49.2} & 3.4 & 9.5 & 10.9 & 11.4 \\
ceeces & 3.0 & 6.0 & 3.9 & 5.0 & 2.7 & 3.5 & 5.9 & \best{9.4} & 8.3 & \second{9.3} \\
core & 27.1 & 30.1 & 29.6 & 30.2 & 30.4 & \best{35.9} & 30.1 & \second{34.5} & 21.8 & 22.9 \\
corpus-of-diverse-styles & 35.9 & 31.3 & 32.8 & 34.8 & 37.5 & 42.4 & 35.2 & \best{44.3} & 42.4 & \second{43.8} \\
endive & 53.8 & 54.2 & 61.6 & 57.7 & 46.8 & 66.7 & 67.0 & 70.0 & \best{74.3} & \second{72.7} \\
enron\_spam & 3.4 & 2.0 & 6.1 & 1.4 & 3.3 & 3.6 & \second{6.3} & \best{41.6} & 1.0 & 1.4 \\
fce\_l1 & 14.8 & 14.5 & 14.4 & 12.1 & 16.3 & \second{18.3} & 15.1 & 17.7 & \best{22.7} & 17.3 \\
gede\_essay\_detection & 74.6 & 38.8 & 59.2 & \second{83.4} & 74.5 & 70.1 & 78.1 & 79.9 & 76.9 & \best{83.8} \\
hate\_speech & 3.6 & 4.9 & 1.6 & 11.3 & \second{11.6} & 0.2 & 0.2 & \best{18.2} & 2.9 & 0.3 \\
hate\_speech\_and\_offensive\_language & 3.6 & 4.4 & 5.1 & \second{25.9} & \best{30.3} & 14.5 & 12.5 & 21.6 & 13.6 & 17.6 \\
MTD DetectRL\_arxiv$^\ddagger$ & 32.6 & 26.0 & 33.9 & \best{41.9} & 36.8 & \second{39.6} & 30.2 & 20.9 & 38.1 & 37.7 \\
MTD DetectRL\_direct\_prompt & 31.8 & 37.6 & \best{53.1} & 31.3 & 29.3 & 18.8 & 36.8 & 36.3 & 41.1 & \second{41.4} \\
MTD DetectRL\_paraphrase\_attacks & 73.0 & 83.2 & 85.6 & \second{97.7} & 84.4 & \best{100.0} & 96.0 & 0.7 & 0.0 & 1.9 \\
MTD DetectRL\_perturbation\_attacks & 17.2 & 27.5 & 40.2 & 49.8 & 63.0 & \best{100.0} & \second{96.0} & 0.8 & 22.3 & 37.3 \\
MTD DetectRL\_prompt\_attacks & 91.9 & 82.2 & 84.4 & 77.5 & 70.4 & \best{100.0} & \second{96.0} & 0.2 & 15.9 & 40.1 \\
MTD DetectRL\_writing\_prompt & 13.0 & 16.8 & 25.9 & 32.1 & 23.3 & \second{34.6} & 27.8 & 32.8 & \best{38.4} & 33.0 \\
MTD DetectRL\_xsum & 15.2 & 15.2 & 19.9 & 18.8 & 21.4 & 18.1 & 26.0 & 36.5 & \best{39.5} & \second{39.4} \\
MTD DetectRL\_yelp\_review & 14.6 & 17.2 & 27.6 & \best{42.6} & 38.2 & 24.9 & 32.4 & \second{38.7} & 34.4 & 38.4 \\
MTD M4\_arxiv$^\ddagger$ & 19.0 & 28.6 & \second{44.1} & 42.6 & 38.0 & 14.9 & \best{53.6} & 14.4 & 38.7 & 36.4 \\
MTD M4\_peerread & 46.3 & 40.7 & 43.7 & 57.7 & 50.0 & 52.9 & \best{65.9} & 58.5 & \second{59.0} & 52.9 \\
MTD M4\_reddit & 43.7 & 17.9 & 32.9 & 49.0 & 44.1 & \second{51.4} & \best{53.6} & 40.5 & 45.9 & 40.3 \\
MTD M4\_wikihow & 12.4 & 16.4 & 21.3 & 14.7 & 10.2 & 9.0 & 32.3 & 15.3 & \best{46.6} & \second{36.6} \\
MTD M4\_wikipedia$^\ddagger$ & 15.2 & 14.8 & 24.8 & 17.3 & 3.0 & 6.4 & \best{48.8} & 23.4 & \second{40.9} & 34.2 \\
MTD MAGE\_cmv & \second{27.3} & 21.3 & 25.7 & 23.0 & 23.8 & 17.1 & \best{32.5} & 18.7 & 24.7 & 23.1 \\
MTD MAGE\_eli5 & 19.2 & 17.8 & 21.4 & \second{24.5} & 23.2 & 13.6 & \best{29.7} & 12.4 & 20.5 & 20.2 \\
MTD MAGE\_hswag & \second{22.3} & 21.9 & 20.4 & 20.7 & 18.4 & 10.7 & \best{27.1} & 10.3 & 20.3 & 19.6 \\
MTD MAGE\_roct & \second{31.8} & 23.1 & 27.8 & 28.4 & 26.4 & 23.5 & \best{33.2} & 27.3 & 30.3 & 27.6 \\
MTD MAGE\_sci\_gen & 24.8 & 23.9 & \second{25.8} & 21.9 & 20.9 & 13.1 & \best{32.4} & 10.6 & 22.0 & 19.7 \\
MTD MAGE\_squad & 24.1 & 23.9 & \second{26.6} & 12.1 & 13.8 & 6.5 & \best{32.2} & 9.7 & 21.4 & 17.9 \\
MTD MAGE\_tldr$^\ddagger$ & 17.8 & 21.3 & \second{25.1} & 13.4 & 13.2 & 6.0 & \best{29.6} & 10.8 & 20.7 & 21.1 \\
MTD MAGE\_wp & \second{34.3} & 21.8 & 28.3 & 29.6 & 31.1 & 26.7 & \best{34.5} & 31.7 & 33.0 & 31.2 \\
MTD MAGE\_xsum & 16.0 & 18.7 & \second{22.2} & 3.8 & 7.2 & 4.2 & \best{26.5} & 5.7 & 12.3 & 12.0 \\
MTD MAGE\_yelp & 17.0 & 21.5 & \second{22.6} & 14.8 & 14.4 & 14.4 & \best{23.3} & 14.1 & 17.8 & 16.6 \\
MTD PAN24\_news & 20.5 & 15.8 & 27.6 & 6.3 & 4.0 & 9.2 & \best{31.3} & 18.8 & \second{29.5} & 26.9 \\
MTD PAN25/26\_essays & 19.6 & 19.2 & 28.1 & 20.3 & 15.9 & 14.9 & \best{30.7} & 19.4 & 21.2 & \second{28.3} \\
MTD PAN25/26\_fiction & 38.5 & 30.6 & 34.8 & 34.4 & 28.4 & 41.1 & 39.9 & \second{44.7} & 41.9 & \best{48.2} \\
MTD PAN25/26\_news & 17.4 & 16.1 & \second{23.1} & 6.4 & 5.3 & 11.3 & \best{30.6} & 10.2 & 21.7 & 21.5 \\
MTD PAN25\_collaborative & 37.1 & 25.0 & 36.9 & 42.1 & 40.3 & 39.6 & 40.0 & \second{44.8} & \best{48.7} & 44.6 \\
masc\_text\_genre & 67.9 & 47.9 & 52.0 & 66.9 & 62.6 & \best{78.8} & 65.9 & 70.4 & \second{71.0} & 69.7 \\
pastel\_age & 14.7 & 14.1 & 16.3 & 27.1 & 21.2 & 24.4 & 19.7 & \best{29.1} & 21.5 & \second{27.5} \\
pastel\_education & 13.7 & 13.2 & 18.3 & 13.9 & 16.8 & 20.1 & 18.2 & \best{21.2} & 18.2 & \second{20.2} \\
pastel\_ethnic & 22.5 & 20.7 & \second{26.4} & 24.6 & 23.0 & 25.4 & 25.2 & \best{29.8} & 26.2 & 25.1 \\
pastel\_gender & \best{14.5} & 3.4 & 4.7 & 5.5 & 8.3 & 1.9 & \second{10.9} & 6.3 & 6.2 & 7.2 \\
pastel\_politics & 1.2 & 1.8 & 1.8 & \best{3.9} & 2.4 & 1.9 & 0.7 & 2.0 & 2.1 & \second{2.5} \\
pastel\_tod & 4.0 & 2.4 & 3.9 & \best{5.2} & 3.4 & 2.4 & \second{4.1} & 2.9 & 1.8 & 2.6 \\
sms\_spam & 66.4 & 1.4 & 4.5 & 70.7 & \best{78.2} & \second{73.9} & 41.2 & 1.0 & 57.0 & 55.1 \\
stackexchange\_politeness$^\ddagger$ & \second{1.5} & 0.4 & 0.7 & 0.5 & \best{2.1} & 1.3 & 0.5 & 1.0 & 0.5 & 0.6 \\
telegram-spam-ham & 10.3 & 1.4 & 2.1 & 1.7 & 6.9 & 59.0 & 2.0 & \best{74.5} & 50.0 & \second{62.3} \\
wikipedia\_politeness & \second{2.5} & 0.2 & \best{3.1} & 1.9 & 0.6 & 0.2 & 0.8 & 0.1 & 0.1 & 0.3 \\
x\_genre & 31.6 & 33.8 & 34.3 & 34.4 & \second{37.2} & 32.5 & \best{41.4} & 31.3 & 28.8 & 30.6 \\
\addlinespace
\multicolumn{11}{@{}l}{\textit{All-to-all pair classification (AUC), 23 datasets}} \\
bible\_versions & 54.9 & 55.7 & \best{60.0} & 54.6 & 54.2 & 56.3 & \second{59.8} & 54.4 & 57.2 & 56.9 \\
blog\_age$^\ddagger$ & 55.9 & 60.2 & 58.7 & 60.2 & 59.3 & \best{67.3} & 58.4 & \second{66.6} & 64.8 & 64.3 \\
blog\_gender$^\ddagger$ & 53.5 & 54.5 & 54.2 & 63.3 & 60.7 & \second{71.3} & 54.9 & \best{72.0} & 69.5 & 68.0 \\
ceeces & 51.4 & 52.5 & 52.3 & 51.9 & 51.9 & 52.8 & 52.0 & 52.9 & \second{53.0} & \best{53.2} \\
core & 63.3 & 61.0 & 59.1 & 65.8 & 63.6 & \second{66.6} & 62.5 & \best{71.2} & 65.1 & 65.6 \\
corpus-of-diverse-styles & 67.7 & 71.9 & 71.4 & 68.3 & 67.1 & 72.4 & \second{73.9} & 72.5 & \best{74.5} & 73.6 \\
endive & 75.6 & 79.6 & 83.3 & 81.8 & 79.8 & \best{88.7} & \second{88.3} & 86.1 & 88.1 & 87.2 \\
enron\_spam & 55.4 & 51.8 & 55.0 & 58.4 & 56.9 & \second{65.1} & 54.4 & \best{68.8} & 61.4 & 61.3 \\
fce\_l1 & 52.1 & 53.2 & 52.8 & 56.1 & 55.4 & 54.5 & 53.9 & 59.4 & \best{61.9} & \second{60.7} \\
hate\_speech & 53.7 & 51.8 & 51.0 & \second{56.6} & \best{56.8} & 55.8 & 51.6 & 55.8 & 52.0 & 52.1 \\
hate\_speech\_and\_offensive\_language & 54.7 & 56.4 & 56.5 & \best{63.8} & \second{63.6} & 60.5 & 58.6 & 61.3 & 59.2 & 59.1 \\
masc\_text\_genre & 85.2 & 80.8 & 83.8 & 84.5 & 81.1 & \best{91.1} & 85.5 & \second{90.3} & 88.3 & 88.2 \\
pastel\_age & 56.5 & 56.9 & 56.9 & 56.7 & 56.3 & \best{58.6} & \best{58.6} & 57.7 & 58.3 & \second{58.4} \\
pastel\_education & 53.5 & 54.4 & 55.3 & 53.8 & 53.8 & 54.1 & 55.2 & 54.9 & \best{55.6} & \second{55.4} \\
pastel\_ethnic & 60.3 & 61.8 & 60.9 & 61.8 & 61.6 & 61.6 & \best{66.1} & 61.9 & 62.7 & \second{63.3} \\
pastel\_gender & \second{53.6} & 51.5 & 51.9 & 52.9 & 52.9 & \best{54.0} & 53.2 & 53.1 & 53.0 & 53.1 \\
pastel\_politics & 50.9 & 51.5 & 51.4 & \second{52.0} & 51.8 & \best{52.2} & 51.3 & 51.6 & 51.8 & 51.9 \\
pastel\_tod & 51.8 & 50.8 & 50.7 & \best{52.4} & \best{52.4} & \second{51.9} & 51.6 & 51.3 & 51.2 & 51.3 \\
sms\_spam & \second{76.0} & 58.9 & 58.8 & 72.2 & 66.1 & 73.0 & 70.8 & \best{81.6} & 72.0 & 70.9 \\
stackexchange\_politeness$^\ddagger$ & 51.5 & 50.3 & 50.4 & \second{52.2} & 52.1 & 51.5 & 51.2 & \best{52.5} & 51.2 & 51.4 \\
telegram-spam-ham & 60.6 & 54.3 & 55.5 & 59.0 & 56.6 & \second{66.5} & 58.4 & \best{72.1} & 65.5 & 65.3 \\
wikipedia\_politeness & 52.1 & 50.5 & 51.3 & \second{52.6} & 52.2 & 51.8 & 51.3 & \best{52.7} & 51.4 & 51.7 \\
x\_genre & 67.7 & \best{72.9} & 69.6 & 69.6 & 67.7 & 68.3 & \second{71.9} & 71.1 & 68.6 & 69.0 \\
\addlinespace
\multicolumn{11}{@{}l}{\textit{Pre-defined pair classification (AUC), 26 datasets}} \\
enron\_authorship\_corpus & 67.1 & 82.1 & 81.1 & \best{94.4} & 90.6 & 90.9 & 87.4 & 89.2 & 91.9 & \second{92.4} \\
pan13\_AV & 60.7 & \second{90.6} & 84.8 & 75.9 & 79.5 & 89.7 & 83.5 & 90.2 & \best{96.9} & \best{96.9} \\
pan14\_AV\_corpus1\_essays & 54.7 & 73.4 & 75.2 & \best{80.0} & 67.5 & 68.2 & 72.0 & 62.7 & \second{78.8} & 74.8 \\
pan14\_AV\_corpus1\_novels & 79.6 & 52.3 & 58.1 & 72.8 & \best{85.5} & 77.0 & 64.4 & \second{82.0} & 78.8 & 79.0 \\
pan14\_AV\_corpus2\_essays & 47.1 & 69.9 & 70.1 & \second{75.6} & 65.8 & 66.0 & 73.1 & 54.5 & \best{75.9} & 72.5 \\
pan14\_AV\_corpus2\_novels & 74.3 & 44.1 & 50.3 & 72.5 & \second{80.2} & 73.8 & 57.8 & \best{81.6} & 78.3 & 77.6 \\
pan15\_AV & 73.5 & 61.9 & 73.4 & 61.4 & 56.6 & \second{84.5} & 69.4 & \best{86.4} & 83.8 & 83.3 \\
pan18\_style change$^\ddagger$ & 91.7 & 68.0 & 65.1 & 89.3 & 89.3 & 91.6 & 76.8 & \best{95.2} & \second{94.6} & 94.5 \\
pan20\_AV$^\ddagger$ & 77.8 & 82.6 & 85.0 & 92.7 & 88.8 & 91.9 & 89.3 & 95.2 & \second{96.3} & \best{96.5} \\
pan21\_AV$^\ddagger$ & 76.8 & 85.9 & 83.6 & 90.9 & 86.0 & 91.0 & 89.5 & 92.4 & \best{94.6} & \second{94.2} \\
pan22\_style change\_advanced$^\ddagger$ & 61.3 & 72.9 & 69.7 & 78.5 & 78.7 & 72.9 & 71.7 & 76.3 & \best{81.3} & \second{80.9} \\
pan22\_style change\_basic$^\ddagger$ & 61.3 & 73.9 & 68.9 & 79.8 & 80.9 & 73.6 & 71.4 & 78.1 & \second{83.1} & \best{83.4} \\
pan22\_style change\_sentence$^\ddagger$ & 56.8 & 62.8 & 58.8 & \second{67.2} & \best{67.7} & 61.6 & 62.5 & 61.9 & 66.1 & 66.6 \\
pan23\_style change\_easy & 89.6 & 82.7 & 78.8 & 92.1 & 92.0 & \second{93.7} & 85.2 & \best{96.6} & 93.3 & 93.0 \\
pan23\_style change\_hard & 53.5 & 70.0 & 66.7 & 67.4 & 67.0 & 62.9 & 66.9 & 62.7 & \best{73.1} & \second{72.1} \\
pan23\_style change\_medium & 65.8 & 76.9 & 70.9 & 80.2 & \best{82.4} & 80.2 & 74.9 & 80.4 & \second{81.0} & 80.7 \\
pan24\_style change\_easy & 92.4 & 84.3 & 82.4 & 91.6 & 92.0 & \second{93.8} & 88.7 & \best{96.4} & 93.7 & 93.4 \\
pan24\_style change\_hard & 51.9 & \second{71.7} & 68.4 & 65.0 & 64.9 & 61.7 & 68.9 & 60.6 & \best{71.9} & 71.3 \\
pan24\_style change\_medium & 64.9 & 73.7 & 78.2 & 70.5 & 79.6 & \second{82.1} & 69.6 & \best{85.1} & 78.6 & 79.8 \\
pan25\_style change\_easy & 83.5 & 75.6 & 70.0 & 75.0 & 72.9 & 82.8 & 82.6 & \best{91.4} & 87.3 & \second{88.6} \\
pan25\_style change\_hard & 26.4 & \best{58.1} & \second{55.7} & 41.7 & 41.1 & 38.1 & 48.1 & 33.1 & 53.7 & 51.8 \\
pan25\_style change\_medium & 58.7 & 64.1 & 64.4 & 70.2 & 69.2 & 73.3 & 68.6 & 78.4 & \second{78.8} & \best{79.2} \\
pan26\_style change\_easy$^\ddagger$ & 98.2 & 80.5 & 77.5 & 95.8 & 95.2 & 97.9 & 92.2 & \best{99.7} & 98.5 & \second{98.7} \\
pan26\_style change\_hard$^\ddagger$ & 65.1 & 65.2 & 61.2 & 64.2 & 65.4 & 67.0 & 67.6 & 69.4 & \second{70.4} & \best{70.7} \\
pan26\_style change\_medium$^\ddagger$ & 69.6 & 66.0 & 62.6 & 68.7 & 69.7 & 71.6 & 67.3 & \best{75.5} & 74.3 & \second{74.5} \\
radiotalk & 49.0 & 48.8 & 49.3 & 50.8 & \best{51.1} & 49.9 & 49.2 & \second{50.9} & 49.6 & 49.5 \\
\addlinespace
\multicolumn{11}{@{}l}{\textit{Order alignment (distractor accuracy), 11 datasets}} \\
ASSET & 0.1 & \best{30.2} & \second{25.0} & 0.6 & 1.2 & 0.3 & 14.5 & 0.0 & 1.0 & 0.5 \\
OneStopEnglishCorpus & 27.9 & 30.1 & \second{32.6} & 28.5 & 29.3 & 27.9 & \best{33.7} & 29.4 & 30.8 & 30.9 \\
STEL\_feature & 2.5 & \second{3.3} & \best{13.4} & 1.8 & 2.2 & 2.1 & 2.9 & 1.1 & 1.4 & 1.7 \\
STEL\_register & 3.2 & \second{45.1} & \best{47.1} & 8.4 & 8.1 & 14.0 & 32.5 & 7.1 & 23.4 & 21.2 \\
StylePTB & 3.1 & \best{30.4} & \second{22.1} & 3.6 & 3.6 & 3.7 & 20.3 & 2.1 & 14.0 & 12.0 \\
SynthSTEL\_feature & 3.9 & \second{21.1} & \best{71.0} & 1.8 & 2.3 & 2.0 & 17.9 & 0.8 & 4.7 & 4.6 \\
SynthSTEL\_register & 0.5 & 18.4 & \best{75.6} & 1.0 & 1.7 & 1.6 & \second{22.4} & 0.2 & 2.4 & 2.7 \\
corpus-of-diverse-styles & 10.2 & \second{62.5} & \best{65.5} & 16.2 & 14.6 & 21.5 & 38.1 & 15.1 & 37.6 & 34.8 \\
graded\_formality & 33.0 & 35.6 & \best{43.8} & 32.4 & 31.1 & 36.0 & \second{41.2} & 36.2 & 37.1 & 37.9 \\
parallel\_shakespeare & 16.2 & 33.8 & \best{46.3} & 18.0 & 12.7 & 26.5 & \second{44.2} & 13.9 & 25.3 & 24.1 \\
twitter\_aave\_sae$^\ddagger$ & 13.2 & \best{44.8} & \second{44.2} & 11.7 & 9.6 & 19.3 & 38.8 & 13.8 & 36.2 & 33.6 \\
\addlinespace
\multicolumn{11}{@{}l}{\textit{Retrieval (MRR), 4 datasets}} \\
amazon & 87.2 & 89.4 & 89.7 & \best{99.6} & \best{99.6} & 94.6 & 94.9 & 95.8 & \second{98.0} & 97.7 \\
fanfiction$^\ddagger$ & 46.8 & 24.3 & 33.9 & \second{72.5} & \best{74.3} & 61.3 & 51.0 & 62.5 & 62.6 & 62.4 \\
pan18\_cross-domain AA$^\ddagger$ & 21.2 & 36.2 & 39.6 & 44.9 & 51.8 & 44.0 & 55.2 & 53.9 & \second{60.9} & \best{62.8} \\
stackexchange\_retrieval$^\ddagger$ & 53.5 & 33.5 & 35.3 & \best{85.7} & \second{84.8} & 67.9 & 60.3 & 70.8 & 77.6 & 77.0 \\
\addlinespace
\multicolumn{11}{@{}l}{\textit{Probing (average), 4 datasets}} \\
probing\_amazon & 53.7 & 57.1 & \second{62.8} & 56.2 & 57.0 & 52.9 & \best{63.8} & 54.2 & 53.3 & 53.7 \\
probing\_blog$^\ddagger$ & 51.8 & 57.2 & \second{63.9} & 53.3 & 54.2 & 53.8 & \best{65.5} & 51.9 & 50.8 & 51.5 \\
probing\_reddit & \best{55.7} & 48.1 & \second{55.0} & 51.5 & 52.7 & 48.8 & 52.4 & 50.5 & 50.1 & 50.4 \\
probing\_stackexchange$^\ddagger$ & \best{55.0} & 47.7 & 49.8 & 51.2 & 51.1 & 43.9 & \second{52.2} & 49.2 & 48.9 & 48.9 \\
\end{longtable}}

\end{document}